\documentclass{article}

\usepackage[T1]{fontenc}
\usepackage{microtype}
\usepackage{graphicx}
\usepackage{booktabs}
\usepackage{array}
\usepackage{amsmath}
\usepackage{amssymb}

\usepackage{hyperref}

\newcommand{\appref}[1]{\hyperref[#1]{Appendix~\ref*{#1}}}

\usepackage[preprint]{icml2027}

\usepackage{etoolbox}
\makeatletter
\patchcmd{\@sict}{\refstepcounter{#1}}{\refstepcounter{#1}\def\@currentlabelname{#7}}{}{\PackageError{main}{patch of \string\@sict\space failed}{}}
\makeatother

\usepackage{amsmath,amsfonts,bm}

\def\eqref#1{equation~\ref{#1}}

\def\1{\bm{1}}

\DeclareMathAlphabet{\mathsfit}{\encodingdefault}{\sfdefault}{m}{sl}
\SetMathAlphabet{\mathsfit}{bold}{\encodingdefault}{\sfdefault}{bx}{n}

\icmltitlerunning{When to Write, Revise, and Retire: Asset Lifecycle Management for LLM Agents}

\begin{document}

\twocolumn[
  {\noindent
    \includegraphics[height=0.8cm]{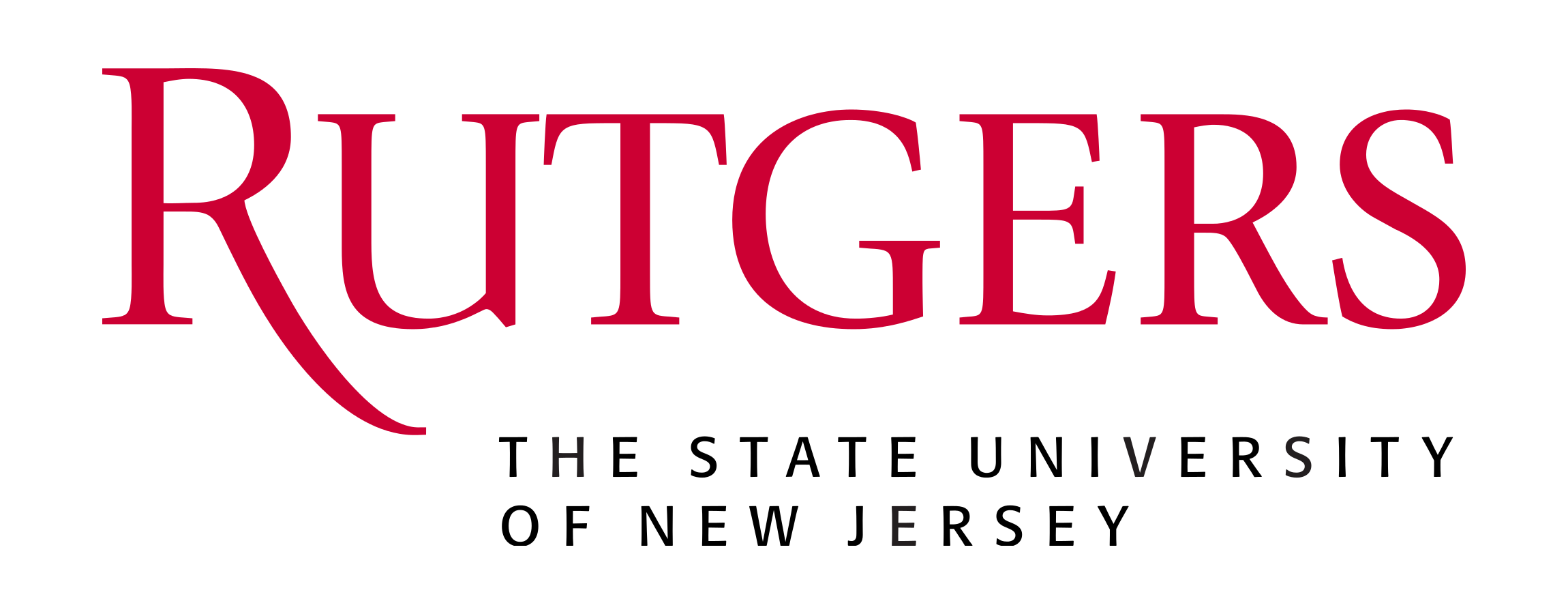}%
    \hspace{0.8cm}%
    \raisebox{0.1cm}{\includegraphics[height=0.47cm]{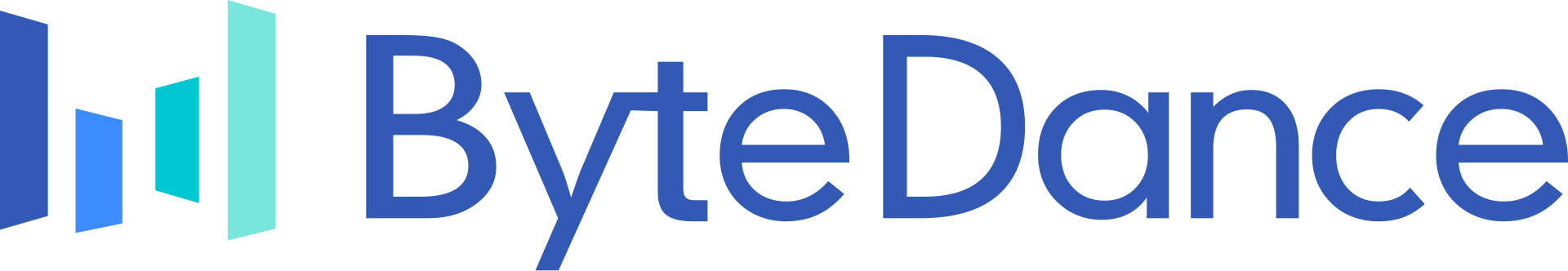}}%
    \par}
  \vskip 0.1in

  \icmltitle{When to Write, Revise, and Retire:\texorpdfstring{\\}{ } Asset Lifecycle Management for LLM Agents}

  \icmlsetsymbol{equal}{*}

  \begin{icmlauthorlist}
    \icmlauthor{Yang Zhou}{rut}
    \icmlauthor{Chao Feng}{byte}
    \icmlauthor{Can Jin}{rut}
    \icmlauthor{Zihan Dong}{rut}
    \icmlauthor{Shiyu Zhao}{rut}
    \icmlauthor{Yuhan Xia}{byte}
    \icmlauthor{Joy Guo}{byte}
    \icmlauthor{Jing Zhu}{byte}
    \icmlauthor{Dimitris N. Metaxas}{rut}
    \icmlauthor{Shaoyang Li}{byte}
  \end{icmlauthorlist}

  \icmlaffiliation{rut}{Department of Computer Science, Rutgers University, Piscataway, New Jersey, USA}
  \icmlaffiliation{byte}{Trust and Safety, ByteDance, San Jose, California, USA}

  \icmlcorrespondingauthor{Yang Zhou}{eta.yang@rutgers.edu}
  \icmlcorrespondingauthor{Dimitris N. Metaxas}{dnm@cs.rutgers.edu}
  \icmlcorrespondingauthor{Shaoyang Li}{lishaoyang.10@bytedance.com}

  \icmlkeywords{LLM agents, recursive self-improvement, agent memory, tools and skills}

  \vskip 0.3in
]

\printAffiliationsAndNotice{}

\begin{abstract}
Experience from a completed task can support later tasks only if an agent
stores it in a reusable form, retrieves it when relevant, and revises it when
later use exposes mistakes. We present Ouroboros, a framework that stores
tools, skills, and memories in one persistent pool and lets three agents
manage it: a Worker executes tasks, a Judge assesses execution traces and the
contribution of each delivered asset, and a Manager writes, revises, and
retires assets without modifying the ones the agent started with. We
further build a theoretical framework that estimates the benefit of further
evolution, bounds the harm of each asset, and characterizes the
compression of stored knowledge that best balances coverage against
redundancy. On five public benchmarks, evolution yields significant paired
gains in every case, including AppWorld Test (86.1\% to 90.7\%) and
ScienceWorld (83.9\% to 95.3\%). When the Manager amends, consolidates, and
retires assets, the AppWorld pool stays at about one fifth the size of a pool
that only grows, while reaching higher task and scenario completion. Asset
records further show that evolved assets are reused across tasks, that the
best compression level depends on the retrieval method, and that the gain
from further evolution diminishes.
\end{abstract}

\section{Introduction}

Large language model (LLM) agents are increasingly used in task streams rather
than isolated prompts. Across these tasks, an agent repeatedly encounters the
same tool interfaces, planning patterns, and failure modes. Experience from an
earlier task could therefore improve a later one. The difficulty is that
experience is not useful merely because it is stored: it must be represented
at a usable level of abstraction, found when it is relevant, and corrected
when later use reveals that it is incomplete or misleading.

Work on recursive self-improvement (RSI) explores this problem from several
directions. Memory-based agents store reflections or episodic experience; tool-
and skill-oriented agents acquire reusable procedures or executable
capabilities; and other systems change agent code, models, or learning
procedures. These directions establish important pieces of RSI, but
they leave a practical gap between acquiring an experience and managing it over
time. In particular, tools, skills, and memories are usually studied in
separate pathways, while persistent state is often treated as something to
append or retrieve. There is less agreement on how an agent should decide what
to preserve, what to revise or retire, and when another update is no longer
worth its cost. The evidence supporting those decisions is also rarely
traceable from a task outcome back to the particular tool, skill, or memory
that the agent used.

We propose Ouroboros, a framework in which an agent improves across a task
stream by maintaining persistent external state, while model parameters stay
fixed. Ouroboros stores tools, skills, and memories as three forms of
\emph{assets} in one pool. An asset is written from experience, delivered to
later tasks, revised, and eventually retired. Revision takes three forms: an
asset is amended when its use exposes a problem, consolidated with similar
assets, or narrowed to a smaller scope. Three agents
divide the work: the Worker solves tasks, the Judge records evidence on task
outcomes and on the contribution of each delivered asset, and the Manager is
the only agent that updates the pool. Every change to the pool is recorded
together with its supporting evidence, so the course of evolution can be
inspected.

On five public benchmarks, Ouroboros with evolution improves over the same
system without evolution in every case (paired $p<.05$), including AppWorld
Test (86.1\% to 90.7\%) and ScienceWorld (83.9\% to 95.3\%), and exceeds the
experience methods ACE~\citep{zhang2026ace} and Dynamic
Cheatsheet~\citep{suzgun2026cheatsheet} on ScienceWorld.

Our contributions are as follows:
\begin{enumerate}
  \item Ouroboros, a framework that manages tools, skills, and memories as one
  versioned pool, with separate agents for task execution, assessment, and
  pool updates, and with the evidence for every update recorded.
  \item A theoretical framework that estimates the remaining gain from further
  evolution, the harm of each asset, and how far the pool should be compressed.
  \item Empirical tests of the theory: the gain from further experience fades
  while unseen demand remains, and the best compression level depends on
  retrieval.
  \item Evidence that maintaining the pool matters as much as growing it: a
  maintained pool is smaller and less redundant than one that only grows, yet
  completes more tasks.
\end{enumerate}

\section{Related Work}

\paragraph{Persistent memory and experiential agents.}
One line of work stores reflections, insights, or episodic experience for
later tasks. Reflexion uses language feedback as verbal
reinforcement~\citep{shinn2023reflexion}; MemGPT manages memory as a context
hierarchy~\citep{packer2023memgpt}; ExpeL, Agent Workflow Memory, and
ReasoningBank distill insights, workflows, or reasoning strategies from past
trajectories~\citep{zhao2024expel,wang2025awm,ouyang2026reasoningbank}; and
A-Mem, Dynamic Cheatsheet, and ACE organize or incrementally revise a
persistent memory or context~\citep{xu2025amem,suzgun2026cheatsheet,zhang2026ace}.
These systems establish the value of retained experience, but each centers
on a single store. They do not provide a common lifecycle across executable
tools, procedural skills, and declarative memories, including versioning,
scope narrowing, and retirement.

\paragraph{Tool and skill acquisition.}
Toolformer learns when to call external tools~\citep{schick2023toolformer};
LATM and CREATOR let language models create reusable
tools~\citep{cai2024latm,qian2023creator}; Voyager builds a growing skill
library~\citep{wang2024voyager}; and Evo-Harness compiles execution context
into reusable harness skills~\citep{wei2026evoharness}. SkillsBench and
SkillFlow evaluate whether such skills transfer across
tasks~\citep{li2026skillsbench,zhang2026skillflow}. These approaches clarify
how capabilities are generated and selected, but treat tool, skill, and memory
construction as separate problems and leave implicit the costs of failed
retrieval, harmful assets, and redundant assets that displace useful ones.
Ouroboros places the three asset forms under one lifecycle and records the
evidence for each update.

\paragraph{Recursive self-improvement and evaluation.}
Other RSI systems modify the agent's code or the procedure that produces later
agents: the Darwin G{\"o}del Machine and ADAS search over agent
designs~\citep{zhang2026darwin,hu2025adas}, MetaSkill-Evolve also evolves the
skill-improvement procedure~\citep{wang2026metaskill}, and RRSI regularizes
harness edits against overfitting~\citep{xia2026rrsi}; a survey organizes the
field by what, when, how, and where an agent
evolves~\citep{gao2026selfevolving}. Evaluation studies report that agents can
ignore condensed experience~\citep{zhao2026faithful}, that producing harness
updates differs from benefiting from them~\citep{lin2026harnessupdating}, and
that evolution can erode earlier capabilities~\citep{yu2026forget}; and
PAST-Bench evaluates learning across task streams~\citep{xue2026pastbench}.
Our scope is
complementary: model parameters and the optimizer remain fixed, while
cross-task external state evolves. We analyze when further evolution stops
paying off, how harmful an asset is, and how far the pool should be
compressed.

\section{Ouroboros: From Task Traces to Reusable Assets}


\subsection{Architecture and Asset Lifecycle}
\label{sec:architecture}

\begin{figure*}[t]
  \centering
  \includegraphics[width=\linewidth]{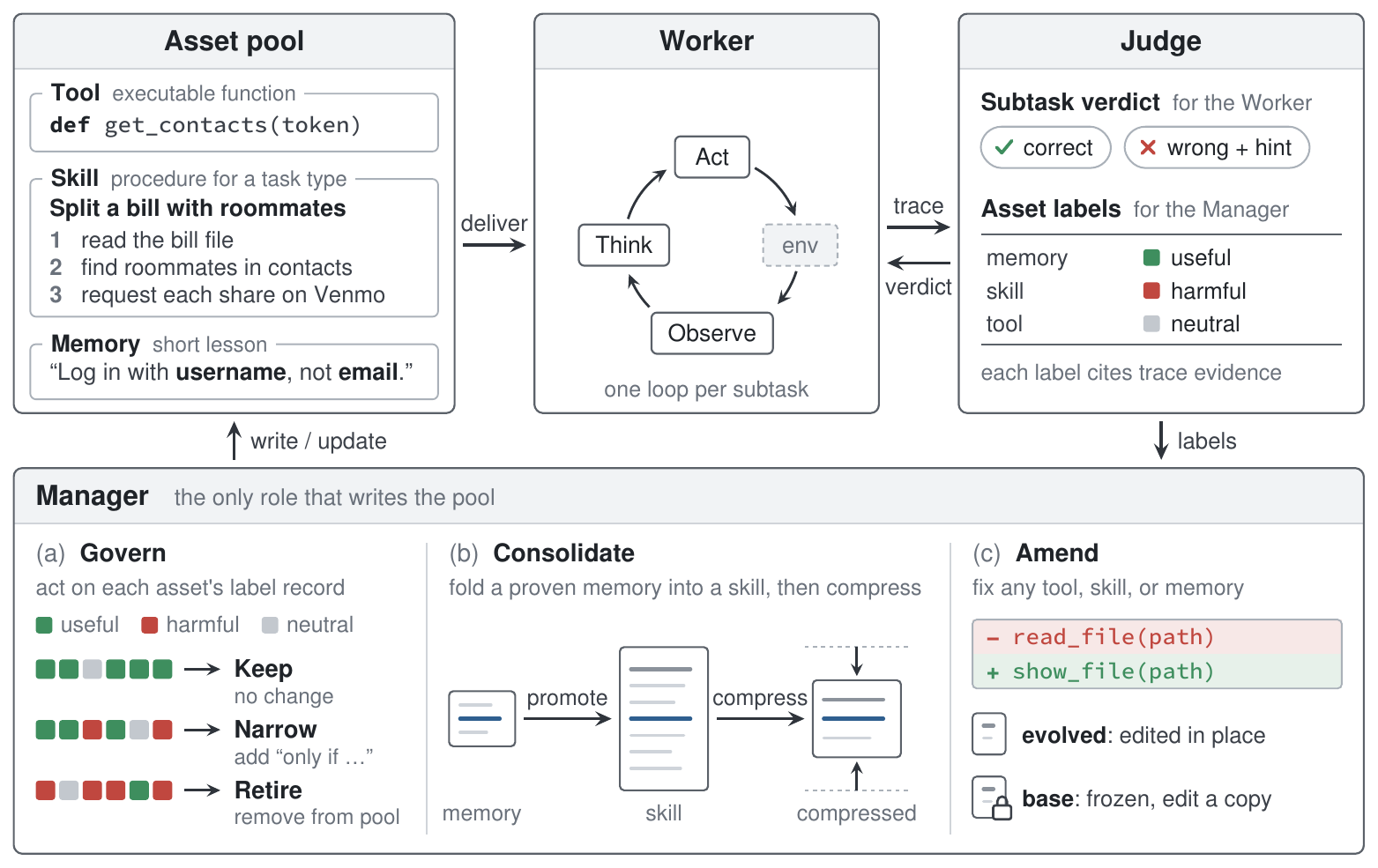}
  \caption{Asset lifecycle. The Worker runs a think--act--observe loop for
  each subtask with the delivered assets. The Judge returns a verdict to the
  Worker and a contribution label for each delivered asset to the Manager.
  The Manager, the only writer of the pool, (a) keeps, narrows, or retires
  assets by their label records, (b) promotes proven memories into skills
  and compresses long skills, and (c) amends any asset, editing evolved
  assets in place and base assets through an evolved copy.}
  \label{fig:asset-lifecycle}
\end{figure*}

\paragraph{Assets.}
\autoref{fig:asset-lifecycle} shows the asset pool $L_n$ after task $n$, which
holds three asset forms. A tool is an
executable Python function with an interface description; a skill is a
natural-language procedure for a class of tasks, together with the tools it
relies on; and a memory is a short lesson of strategic, procedural, or
tool-usage type. Every asset records its provenance, either base (provided
before evolution) or evolved (written or revised by the Manager), together
with its version, source task, delivery count, and the numbers of useful and
harmful labels it has received. These records drive the cross-task governance
described below and support the asset-level analyses in
\autoref{sec:cross-task-reuse}.

\paragraph{Task loop.}
At task $x_n$, the Manager applies a retrieval policy $r$ to deliver
$A_n=r(L_{n-1},x_n)$ under a delivery budget $|A_n|\leq k$:
semantic and keyword recall propose candidates, and a language-model
curation step selects the delivered set. The Worker plans the task as layers
of subtasks and can request a subtask-specific delivery under the same budget.
For each subtask, the Judge returns two outputs. A worker-facing verdict,
produced without ground truth, guides the next planning layer; a
contribution label in $\{\text{useful},\text{harmful},\text{neutral}\}$ for each
delivered asset, with supporting trace evidence, is returned only to the Manager. The role-level
procedures are given in \appref{sec:agent-protocol}.

\paragraph{Writing and amendment.}
After each task, the Manager distills lessons into memories, successful
trajectories into skills, and reusable code into tools. New candidates are
deduplicated against the pool, and tools must pass sandbox tests before
registration. Amendments are structured edits to an asset's description or
code. A base asset is never edited: the change is applied to an evolved copy,
and if validation fails, the prior version remains active. The Manager is the
sole writer of persistent state; the Worker and Judge never modify the pool.

\paragraph{Cross-task governance.}
Every fixed number of tasks, the Manager reviews accumulated contribution-label
counts.
Memories that are repeatedly useful and rarely harmful are promoted into a
matching skill; assets with a useful record but recent harm have their scope
narrowed; harm-dominant assets are retired; and pairs whose similarity
reaches the consolidation threshold $\tau$ are merged into one asset.
Default thresholds and intervals are listed in \appref{sec:agent-protocol}
(\autoref{tab:default-settings}).

\subsection{Theoretical Analysis}
\label{sec:theory}

\begin{figure*}[t]
  \centering
  \includegraphics[width=\linewidth]{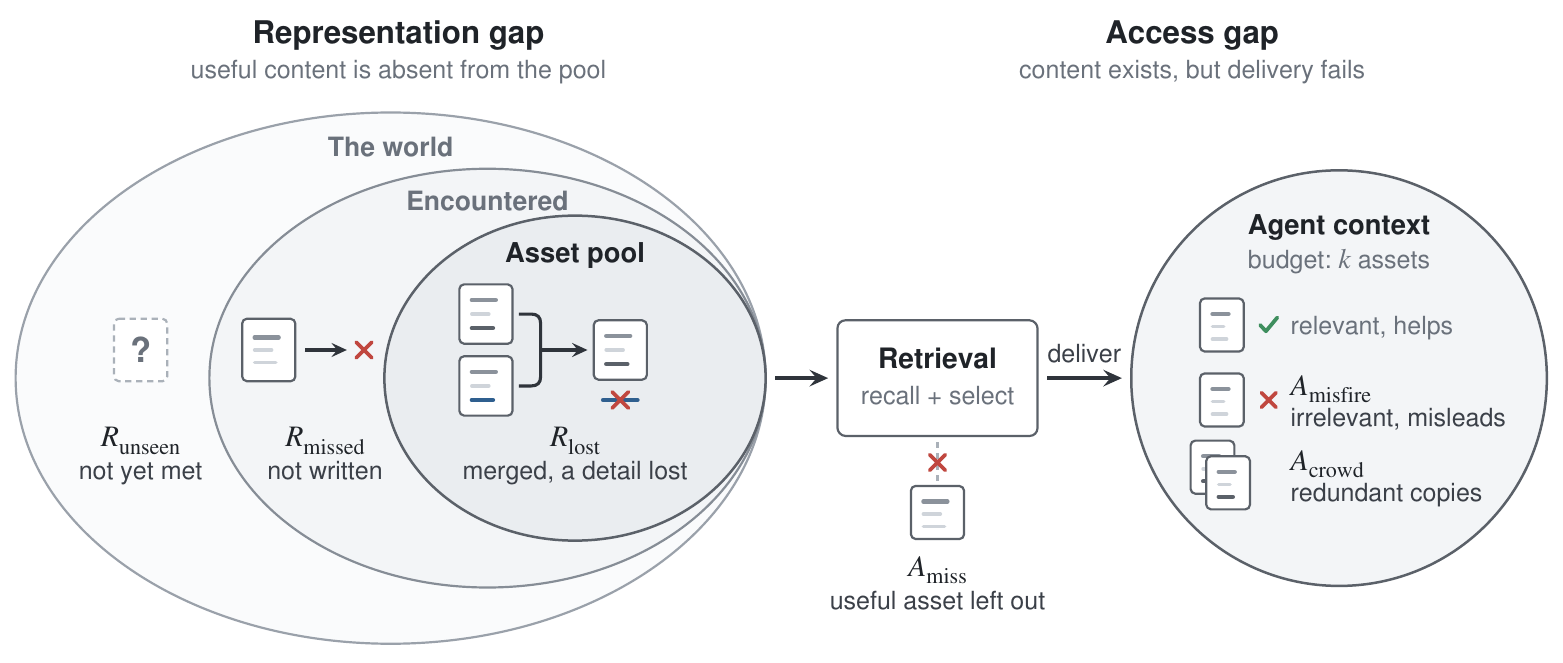}
  \caption{Sources of the six loss terms in \autoref{eq:loss}. Representation
  losses arise before delivery; access losses arise when the current pool is
  delivered.}
  \label{fig:gap-decomposition}
\end{figure*}

\paragraph{Loss decomposition.}
Let $x_1,x_2,\ldots$ be tasks drawn from a stationary distribution $D$, with
$L_n$, $r$, and $k$ as defined in \autoref{sec:architecture}. Write
$U(L_n,r;x)$ for task utility, $U^\star$ for the expected utility of an ideal
pool under the same budget, and $C(n)$ for expected cumulative
asset-management cost. With $\lambda>0$ converting cost to utility units, the
additive accounting model in \appref{sec:theory-proofs} decomposes the
loss into six loss terms and the management cost:
\begin{equation}
\begin{split}
\mathcal{L}(n)={}&U^\star-\mathbb{E}[U(L_n,r;x)]+\lambda C(n)\\
={}&R_{\mathrm{unseen}}(n)+R_{\mathrm{missed}}(n)
 +R_{\mathrm{lost}}(n,\tau)\\
&+A_{\mathrm{miss}}(n,q,k)+A_{\mathrm{misfire}}(n,q,k)\\
&+A_{\mathrm{crowd}}(n,\tau,q,k)+\lambda C(n).
\end{split}
\label{eq:loss}
\end{equation}
Consolidation compresses the pool through $\tau$, and $q$ summarizes retriever
quality. The first three terms are representation gaps, in which useful
content is absent from $L_n$: a need has not appeared, appeared but was not
written, or was written and later erased by compression. The last three are
access gaps, in which the content exists but its delivery fails: a suitable
asset was omitted, an irrelevant delivered asset interfered, or redundant
assets consumed the finite delivery budget.
\autoref{fig:gap-decomposition} locates each term in the lifecycle stage at
which its loss is incurred.

The comparisons below hold $R_{\mathrm{missed}}$ and $A_{\mathrm{miss}}$
fixed to isolate three lifecycle questions: the coverage gain from further
experience, the trade-off between compression and crowding, and the revision
of harmful assets. Derivations and their regularity conditions are given in
\appref{sec:theory-proofs}.

\paragraph{Marginal coverage and the evolution boundary.}

To isolate the coverage benefit, suppose each task independently exposes one
of countably many need types $i$ with probability $p_i$, and the first
occurrence of a type creates an asset that is retrieved perfectly thereafter.
The unseen representation loss and its one-observation margin are then
\begin{equation}
\begin{aligned}
R_{\mathrm{unseen}}(n)=M_0(n)&=\sum_i p_i(1-p_i)^n,\\
R_{\mathrm{unseen}}(n)-R_{\mathrm{unseen}}(n+1)
 &=\sum_i p_i^2(1-p_i)^n.
\end{aligned}
\label{eq:coverage}
\end{equation}
The margin is nonnegative and nonincreasing in $n$. Under heavy-tailed
demand, the remaining
unseen mass can stay appreciable after the return of one additional
observation has become small.

Consider one update followed by $T_{\mathrm{rem}}$ tasks with no further
writes, and let $\Delta$ denote the change of a term caused by the update.
The update pays off over this horizon exactly when
\begin{equation}
\begin{aligned}
T_{\mathrm{rem}}\bigl[&R_{\mathrm{unseen}}(n)-R_{\mathrm{unseen}}(n+1)
 -\Delta R_{\mathrm{lost}}\\
&-\Delta A_{\mathrm{crowd}}-\Delta A_{\mathrm{misfire}}\bigr]
 >\lambda\Delta C.
\end{aligned}
\label{eq:stopping-rule}
\end{equation}
Here $\Delta C$ includes the update cost and any carrying cost over the
horizon. Under a fixed finite horizon, the diminishing coverage gain
eventually falls below a penalty bounded away from zero; we call the point at
which \autoref{eq:stopping-rule} first fails the evolution boundary.

If task needs are observed and consistently identified, let $f_1$ and $f_2$
count types occurring once and twice in $T\geq2$ independent observations.
The Good--Turing frequency identities~\citep{good1953population} give
\begin{equation}
\begin{aligned}
\mathbb{E}\!\left[\frac{f_1}{T}\right]&=R_{\mathrm{unseen}}(T-1),\\
\mathbb{E}\!\left[\frac{2f_2}{T(T-1)}\right]
 &=R_{\mathrm{unseen}}(T-2)-R_{\mathrm{unseen}}(T-1).
\end{aligned}
\label{eq:frequency}
\end{equation}
Thus $f_1/T$ estimates the level of unseen demand and $2f_2/[T(T-1)]$ its
margin. \autoref{sec:delivery-frequency} applies these statistics to
asset use to examine the evolution boundary.

\paragraph{Compression: representation versus crowding.}

Increasing $\tau$ nominates fewer pairs for consolidation and preserves finer
distinctions, so $R_{\mathrm{lost}}$ decreases, but the larger pool raises
$A_{\mathrm{crowd}}$. With the other terms fixed, an interior optimum
$\tau^\star$ balances the two marginal effects:
\begin{equation}
-\frac{\partial R_{\mathrm{lost}}}{\partial\tau}(\tau^\star)
 =\frac{\partial A_{\mathrm{crowd}}}{\partial\tau}(\tau^\star;q,k).
\label{eq:compression-balance}
\end{equation}
If stronger retrieval makes an additional distinction cheaper at the
margin, i.e., $\partial_{\tau q}^2 A_{\mathrm{crowd}}\leq0$, then
\begin{equation}
\frac{d\tau^\star}{dq}
 =-\frac{\partial_{\tau q}^2 A_{\mathrm{crowd}}}
 {\partial_{\tau\tau}^2 R_{\mathrm{lost}}
  +\partial_{\tau\tau}^2 A_{\mathrm{crowd}}}\geq0.
\label{eq:compression-comparative}
\end{equation}
Better retrieval therefore supports finer retention when it reduces the
marginal crowding cost. This motivates tuning consolidation and retrieval
jointly.

\paragraph{Harmful delivery.}

For one retrieval delivery (one task or subtask), let $S$ be the delivered
asset set and let $v_a(x,S)$ denote the expected utility contribution of asset
$a$. Its exposure is $e_a=\Pr(a\in S)$, its conditional harmful rate is
$h_a=\Pr(v_a<0\mid a\in S)$, and its mean damage on harmful deliveries is
$\ell_a=\mathbb{E}[-v_a\mid a\in S,v_a<0]$. The interference loss
$A_{\mathrm{misfire}}$ is the exposure-weighted damage of harmful deliveries:
\begin{equation}
A_{\mathrm{misfire}}=\sum_a e_a h_a\ell_a .
\label{eq:harm-exposure}
\end{equation}
\appref{sec:theory-proofs} bounds this term and gives a confidence
bound for estimating $h_a$ from Judge labels under adaptive retrieval.

\paragraph{Contribution labels and scope narrowing.}
The Judge assigns each delivered memory a contribution label. For window
$t$, let $N^{\mathrm{u}}_t$, $N^{\mathrm{h}}_t$, and $N^{\mathrm{z}}_t$ be the
counts of useful, harmful, and neutral labels and $N_t$ their sum. We track
the non-useful-label rate $1-u_t^J$, where $u_t^J=N^{\mathrm{u}}_t/N_t$.
Because every harmful label is non-useful, it upper-bounds the harmful-label
rate $h_t^J=N^{\mathrm{h}}_t/N_t$. When evidence localizes harm to a task
region $B$, the Manager can narrow the asset's scope or amend it, while
retaining its use elsewhere; \appref{sec:theory-proofs} compares this
with global retirement.

\paragraph{Lifecycle operations and loss terms.}
The lifecycle operations in \autoref{sec:architecture} act on these
terms. In \autoref{eq:loss}, distillation reduces $R_{\mathrm{unseen}}$ and
$R_{\mathrm{missed}}$, consolidation trades $R_{\mathrm{lost}}$ against
$A_{\mathrm{crowd}}$, scope narrowing and retirement reduce
$A_{\mathrm{misfire}}$, and the review interval bounds the maintenance cost
$\lambda C(n)$.

\section{Experiments}

\subsection{Experimental Setup}
\label{sec:setup}

We evaluate on task collections from five public benchmarks:
AppWorld~\citep{trivedi2024appworld},
SkillsBench~\citep{li2026skillsbench}, SkillFlow~\citep{zhang2026skillflow},
PAST-Bench~\citep{xue2026pastbench}, and ScienceWorld~\citep{wang2022scienceworld}.
The Worker, Judge, and Manager share one model, \texttt{gemini-3.7-flash}. We
compare Ouroboros without evolution, which keeps the base assets, starts with
no evolved assets, and does not evolve, with Ouroboros with evolution, and
with the experience methods ACE~\citep{zhang2026ace},
ReasoningBank~\citep{ouyang2026reasoningbank}, AWM~\citep{wang2025awm}, and
Dynamic Cheatsheet~\citep{suzgun2026cheatsheet}, all run on the same Worker and environment adapter.
Task outcomes use each benchmark's native scorer, separately from the Judge's
contribution labels; SkillsBench scores are pass rates over each method's
scorable tasks. Paired tests between the two Ouroboros arms use tasks scored
in both runs, at the task level for AppWorld. Task selection, run settings, and baseline construction
are given in \appref{sec:experimental-protocol}. We also evaluate the Judge,
Manager, and Worker separately on frozen inputs derived from recorded runs
(\appref{sec:role-benchmark-construction}).

\subsection{Effectiveness of Persistent Evolution}

\autoref{tab:task-outcomes} reports the main comparison. Evolution improves
task outcomes on every benchmark and on both AppWorld splits, with every
paired difference significant at $p<.05$; the largest gains are on
ScienceWorld (83.9\% to 95.3\%) and SkillFlow (58.4\% to 69.3\%).

\begin{table*}[t]
  \caption{Task outcomes of Ouroboros without and with evolution and of external
  experience methods. For AppWorld, the upper row gives task goal completion
  and the lower row scenario goal completion. The
  Ouroboros columns give the mean$\pm$standard deviation over three independent
  runs; each external method is run once. PAST-Bench gives the mean native score as a percentage. $p$ is a two-sided paired test between the two
  Ouroboros arms (exact McNemar, pooled over the run pairs with task-level
  results; Wilcoxon signed-rank for PAST-Bench).}
  \label{tab:task-outcomes}
  \centering
  \small
  \setlength{\tabcolsep}{5pt}
  \begin{tabular}{@{}lccccccc@{}}
    \toprule
    & \multicolumn{3}{c}{Ouroboros} & \multicolumn{4}{c}{External methods} \\
    \cmidrule(lr){2-4}\cmidrule(lr){5-8}
    Dataset & w/o evo. & w/ evo. & $p$ & ACE & \shortstack{Reasoning\\Bank} & AWM & \shortstack{Dynamic\\Cheatsheet} \\
    \midrule
    SkillsBench & 70.3$\pm$1.4\% & 77.4$\pm$0.8\% & .006 & 69.9\% & 75.3\% & 69.5\% & 72.8\% \\
    SkillFlow & 58.4$\pm$1.3\% & 69.3$\pm$1.3\% & $<$.001 & 61.0\% & 61.0\% & 62.2\% & 62.8\% \\
    PAST-Bench & 53.2$\pm$1.0\% & 62.5$\pm$1.1\% & $<$.001 & 56.1\% & 56.8\% & 54.5\% & 61.5\% \\
    ScienceWorld & 83.9$\pm$2.1\% & 95.3$\pm$0.4\% & $<$.001 & 89.3\% & 89.7\% & 90.0\% & 82.6\% \\
    AppWorld Test & 86.1$\pm$1.4\% & 90.7$\pm$3.3\% & .003 & 90.5\% & 88.7\% & 84.5\% & 95.2\% \\
                  & 76.8$\pm$3.6\% & 81.0$\pm$6.8\% &      & 85.7\% & 75.0\% & 75.0\% & 92.9\% \\
    AppWorld Challenge & 78.0$\pm$1.1\% & 82.1$\pm$1.2\% & $<$.001 & 83.5\% & 80.8\% & 77.0\% & 88.0\% \\
                       & 61.6$\pm$3.5\% & 66.4$\pm$1.1\% &         & 68.3\% & 63.3\% & 56.8\% & 78.4\% \\
    \bottomrule
  \end{tabular}
\end{table*}

\paragraph{External experience-method baselines.}
Paired tests against each baseline pool the three runs of Ouroboros with
evolution. On ScienceWorld, Ouroboros with evolution reaches 95.3\%, compared
with 89.3\% for ACE, 89.7\% for ReasoningBank, 90.0\% for AWM, and 82.6\% for
Dynamic Cheatsheet, and all four paired differences are significant
($p<10^{-17}$). On SkillFlow, it reaches 69.3\% against 61.0--62.8\%, and on
PAST-Bench 62.5\% against 54.5--56.8\% for ACE, ReasoningBank, and AWM;
these differences are significant ($p<10^{-4}$), while Dynamic Cheatsheet
reaches 61.5\% on PAST-Bench without a significant paired difference
($p=.138$). On AppWorld, Ouroboros exceeds AWM on both splits ($p<10^{-4}$),
is level with ACE and ReasoningBank, and trails Dynamic Cheatsheet. On
SkillsBench, it reaches 77.4\% against 69.9\% for ACE, 69.5\% for AWM, and
72.8\% for Dynamic Cheatsheet ($p\leq.043$), and 75.3\% for ReasoningBank
without a significant paired difference ($p=.327$). Paired counts, $p$-values, and
token costs are reported in \appref{sec:external-baseline-results}.

\begin{figure*}[t]
  \centering
  \includegraphics[width=\linewidth]{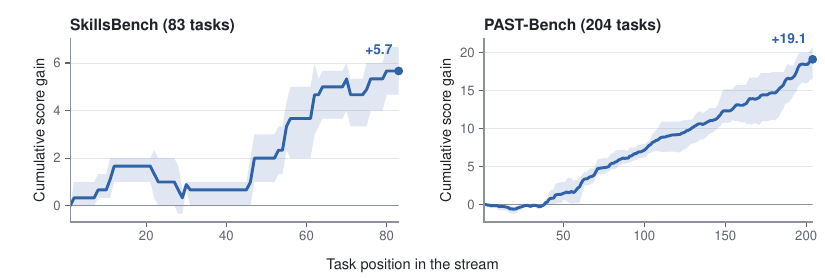}
  \caption{Cumulative score gain of Ouroboros with evolution over Ouroboros
  without evolution in task order on SkillsBench and PAST-Bench, for the two
  arms of \autoref{tab:task-outcomes}. Each task adds its score in a run with
  evolution minus its mean score over the three runs without evolution; a
  gain of 1 equals one task's full score. Lines are means over the three runs
  with evolution and bands give the range (run definitions in
  \appref{sec:protocol-collections}).}
  \label{fig:cumulative-gain}
\end{figure*}

\paragraph{Gains along the task stream.}
\autoref{fig:cumulative-gain} follows the gain of evolution along the two
online streams. In the execution order of each run with evolution, it adds
the run's score on each task minus the mean score of the three runs without
evolution on the same task. On SkillsBench, the gain is 0.7 tasks after the
first 41 tasks and 5.7 tasks after all 83. On PAST-Bench, the gain stays
near zero over the first 40 tasks, reaches 7.6 after 102 tasks, and 19.1
after all 204.

\subsection{Contribution of Each Asset Form}

To separate the contributions of tools, skills, and memories, we repeat the
SkillFlow run with evolution while the Manager writes evolved assets of only
a subset of the three forms. All other settings follow the run with
evolution: each configuration starts from an empty pool, makes two passes over
the 164 tasks, and is scored on the second pass; amendment, retirement, and
delivery of existing assets are unchanged. Each configuration is run three
times. \autoref{tab:asset-form-ablation} reports the results.

\begin{table}[t]
  \caption{SkillFlow task completion when the Manager writes evolved assets of
  only the marked forms (mean$\pm$standard deviation over three runs). The
  first and last rows are Ouroboros without and with evolution from
  \autoref{tab:task-outcomes}.}
  \label{tab:asset-form-ablation}
  \centering
  \small
  \begin{tabular}{@{}cccc@{}}
    \toprule
    Tools & Skills & Memories & Task completion \\
    \midrule
     &  &  & 58.4$\pm$1.3\% \\
    \checkmark &  &  & 60.2$\pm$1.4\% \\
     & \checkmark &  & 60.4$\pm$1.1\% \\
     &  & \checkmark & 66.3$\pm$0.9\% \\
    \checkmark & \checkmark &  & 61.6$\pm$2.2\% \\
    \checkmark &  & \checkmark & 65.4$\pm$2.3\% \\
     & \checkmark & \checkmark & 68.7$\pm$2.1\% \\
    \checkmark & \checkmark & \checkmark & 69.3$\pm$1.3\% \\
    \bottomrule
  \end{tabular}
\end{table}

Evolving only tools or only skills raises completion from 58.4\% to 60.2\%
and 60.4\%, and evolving both reaches 61.6\%. Evolving only memories reaches
66.3\%. Starting from all three forms, withholding tools lowers completion to
68.7\%, withholding skills to 65.4\%, and withholding memories to 61.6\%.

\subsection{Cross-Task Asset Reuse}
\label{sec:cross-task-reuse}

\begin{figure*}[t]
  \centering
  \includegraphics[width=\linewidth]{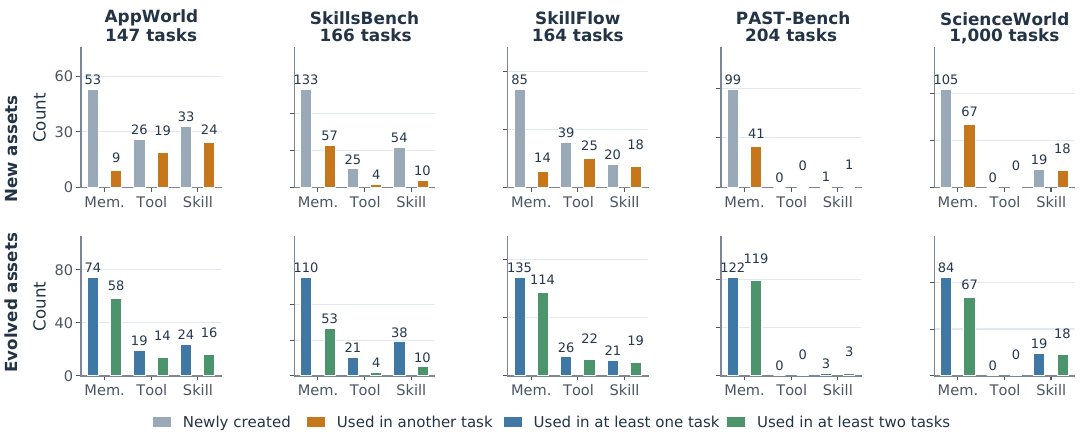}
  \caption{Top: assets created during evolution and later used in another
  task. Bottom: all evolved assets used in at least one or at least two
  distinct tasks. Panels use separate vertical scales.}
  \label{fig:asset-creation-reuse}
\end{figure*}

\autoref{fig:asset-creation-reuse} tracks asset creation and subsequent
cross-task use across five benchmarks. We count an
asset as used when delivered by the Manager, called by the Worker, or
returned by a Worker-initiated memory search. Receiving tasks exclude the
asset's source tasks and follow its creation; retries of the same task are
grouped together; ScienceWorld counts the first 1,000 training variations. On
every benchmark, new assets of each form created during evolution are
later used by other tasks. Reuse breadth, maintenance operations, and
computational cost appear in \appref{sec:reuse-cost-details}.

\subsection{Asset Contribution During Evolution}

\begin{figure*}[t]
  \centering
  \begin{minipage}[t]{.32\linewidth}
    \vspace{0pt}\centering
    \includegraphics[width=\linewidth]{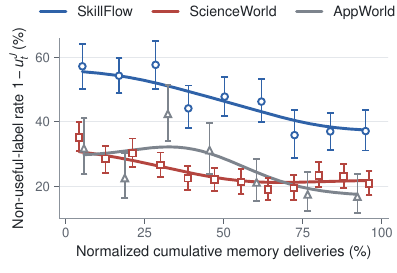}
    \caption{Non-useful-label rate over normalized cumulative memory
    deliveries, with 95\% intervals.}
    \label{fig:misfire-proxy}
  \end{minipage}\hfill
  \begin{minipage}[t]{.32\linewidth}
    \vspace{0pt}\centering
    \includegraphics[width=\linewidth]{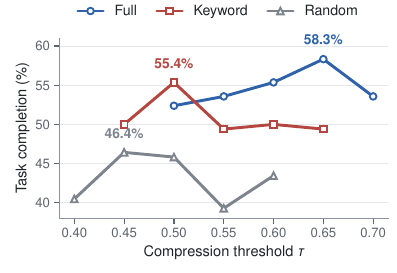}
    \caption{AppWorld task completion versus $\tau$ for three retrieval
    configurations.}
    \label{fig:retriever-thresholds}
  \end{minipage}\hfill
  \begin{minipage}[t]{.32\linewidth}
    \vspace{0pt}\centering
    \includegraphics[width=\linewidth]{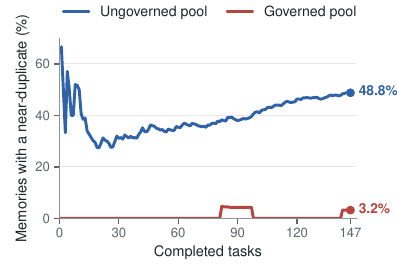}
    \caption{Share of AppWorld pool memories with a near-duplicate (cosine
    similarity $\geq0.8$) after each task, with and without governance.}
    \label{fig:appworld-redundancy}
  \end{minipage}
\end{figure*}

\autoref{fig:misfire-proxy} tracks the non-useful-label rate
$1-u_t^J$ defined in \autoref{sec:theory} over cumulative memory deliveries.
The complement includes neutral and harmful
labels; paired replays below examine the harmful operations directly.
During evolution, the non-useful-label rate falls from 56.3\% to 36.7\% on
SkillFlow, from 31.8\% to 16.8\% on AppWorld, and from 35.2\% to 20.9\% on
ScienceWorld. Harmful labels remain rare in all three streams, so the movement mainly
reflects neutral deliveries becoming useful. Aggregation details and label counts are given in
\appref{sec:contribution-aggregation}.

\subsection{Repairing Harmful Assets and Governance}

\begin{figure*}[t]
  \centering
  \includegraphics[width=\linewidth]{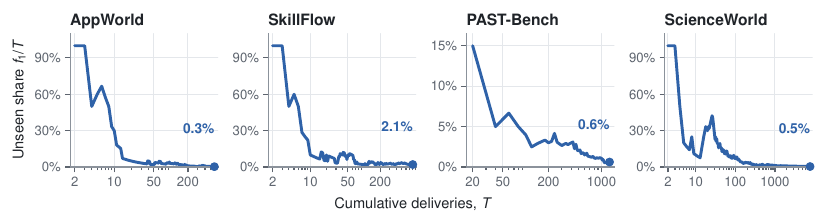}
  \caption{Good--Turing singleton estimate $f_1/T$ of unseen asset demand,
  counting repeated deliveries.}
  \label{fig:delivery-frequency-level}
\end{figure*}

\begin{figure*}[t]
  \centering
  \includegraphics[width=\linewidth]{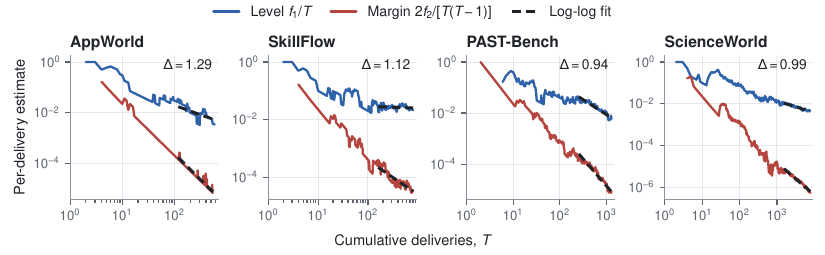}
  \caption{Log--log decay of the level $f_1/T$ and margin $2f_2/[T(T-1)]$.
  Fits exclude the first 20\% of deliveries; $\Delta$ is the fitted exponent
  difference.}
  \label{fig:delivery-frequency-fits}
\end{figure*}

\begin{figure*}[t]
  \centering
  \includegraphics[width=\linewidth]{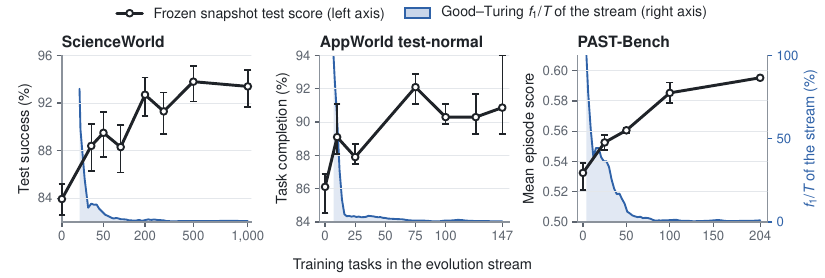}
  \caption{Frozen test score of pool snapshots (black, left axis) and the
  Good--Turing estimate $f_1/T$ of the evolution stream that built them (blue area,
  right axis). Points without evolved assets are means of three runs
  without evolution (\appref{sec:boundary-protocol}). Bars give the Wilson 95\% interval
  on ScienceWorld (pooled over the three runs at zero) and the range over
  repeated runs elsewhere.}
  \label{fig:evolution-boundary}
\end{figure*}

For two amended assets, paired fixed-input replays compare the original and
amended guidance on the same recorded inputs; results are reported in
\appref{sec:scope-revision-replays}, \autoref{tab:scope-revision-replays}.

We compare asset accumulation with and without governance on the same 90
training and 57 development AppWorld tasks. With retirement, amendment, and
consolidation disabled, the ungoverned pool grows almost linearly to 328
evolved memories (\autoref{fig:appworld-growth} in
\appref{sec:compression-large-pool}) and reaches 88.7\% task and 75.0\%
scenario completion on AppWorld Test. The governed pool levels off at about
one fifth of that size, and the three governed runs reach 90.7\% and 81.0\%.
Without governance, near-duplicate and outdated memories accumulate in the
pool; consolidation, amendment, and retirement keep the pool compact while
retaining the assets that later tasks use.
Reconstructing both pools from the vector-store logs shows that the
ungoverned pool is largely redundant (\autoref{fig:appworld-redundancy}): at
the end of the stream, 48.8\% of its memories have a near-duplicate (cosine
similarity $\geq0.8$), against 3.2\% in the governed pool, and the gap
persists at matched pool size (27.4\% vs.\ 3.2\%).

\subsection{Compression and Retrieval}

We examine the interaction between consolidation and retrieval by varying
the consolidation threshold $\tau$ under three retrieval configurations:
Full uses semantic and keyword recall, Keyword uses keyword recall only, and
Random samples memories uniformly from the pool
(\appref{sec:compression-protocol}).
Because the asset pool is small, we cap exposure at two distinct memories per
task so that retrieval remains selective after compression.
\autoref{fig:retriever-thresholds} shows that task completion varies
non-monotonically with $\tau$, and that the threshold at which each
configuration peaks shifts with retrieval strength: $\tau=0.65$ for Full,
$\tau=0.50$ for Keyword, and $\tau=0.45$ for Random. The corresponding
completion rates at those thresholds are 58.3\%, 55.4\%, and 46.4\%.

The higher best-observed threshold under Full is qualitatively consistent
with the comparative prediction in
\autoref{eq:compression-comparative}: stronger retrieval can support finer
retention under the stated complementarity assumption.
The observed variation across configurations therefore motivates selecting
$\tau$ jointly with the retrieval policy $r$.

The same trade-off appears at a larger scale. On the 328-memory ungoverned
AppWorld pool with the default delivery budget, consolidation to
$\tau=0.5$ removes 58\% of the memories (328 to 139) while task completion
stays within 86.3--90.5\% for every threshold and retrieval configuration,
with no paired difference from the unconsolidated pool ($p\geq.26$;
\appref{sec:compression-large-pool}). Under this budget, the three
retrieval configurations also perform similarly, which is why the comparison
above caps exposure at two memories per task.

\subsection{Marginal Coverage and the Evolution Boundary}
\label{sec:delivery-frequency}

On the AppWorld, SkillFlow, PAST-Bench, and ScienceWorld task streams, we
treat memory deliveries as observations
of asset demand and apply the Good--Turing statistics in
\autoref{eq:frequency}. The singleton estimate $f_1/T$ tracks the probability
of encountering an asset not yet observed in use, while
$2f_2/[T(T-1)]$ tracks the marginal reduction with further exposure.
\autoref{fig:delivery-frequency-level} shows the remaining unseen demand,
and \autoref{fig:delivery-frequency-fits} compares its decay with that of
the marginal gain. The latter decays faster in all four streams, with fitted
exponent differences of 0.94--1.29. Residual demand can therefore persist after the gain from another observation
has become small, which is the regime in which the evolution boundary in
\autoref{eq:stopping-rule} applies.

\paragraph{Snapshots along the stream.}
To relate the estimate to task outcomes, we evolve one pool from the base
assets on ScienceWorld, AppWorld, and PAST-Bench, save the pool at several
points of the stream, and evaluate each saved pool frozen on a fixed set of
tasks (\appref{sec:boundary-protocol}). \autoref{fig:evolution-boundary}
plots the score of each snapshot against $f_1/T$ of the stream that produced
it. While $f_1/T$ is still falling quickly, further evolution raises the
score: on ScienceWorld from 83.9\% without evolved assets to 92.7\% after 200
training variations, on AppWorld from 86.1\% to 92.1\% after 75 tasks, and on
PAST-Bench from 53.2\% to 58.5\% after 100 episodes. Once $f_1/T$ has settled
near 1\%, further evolution changes the score little: ScienceWorld reaches
93.4\% after 1,000 variations, AppWorld stays within 90.3--92.1\% up to 147
tasks, and PAST-Bench reaches 59.5\% after 204 episodes. Stopping while $f_1/T$
is still high therefore forgoes accuracy, whereas evolution past the point at
which it flattens adds cost without a matching gain, consistent with the
evolution boundary in \autoref{eq:stopping-rule}.

\section{Conclusion}

Ouroboros manages tools, skills, and memories through a shared lifecycle that
separates execution, assessment, and persistent updates. Experience can be
retained in different forms, selected for later tasks, and revised while the
base assets remain unchanged. The loss decomposition connects this lifecycle
to coverage, compression, retrieval, harmful delivery, and maintenance cost.
Experiments examine persistent reuse, the interaction between compression and
retrieval, and the diminishing marginal gain that shapes the evolution
boundary. Trace-level cases and paired replays show how later execution
provides evidence for repairing stored guidance.

\section*{AI Disclosure Statement}
Generative AI tools assisted with code writing and manuscript polishing. The
authors thoroughly reviewed all AI-assisted output and take full responsibility
for it. The proposed framework itself relies on large language models, as
described in the paper.

\section*{Impact Statement}
This paper presents work whose goal is to advance the field of Machine
Learning. There are many potential societal consequences of our work, none
which we feel must be specifically highlighted here.

\bibliography{references}
\bibliographystyle{icml2027}

\newpage
\appendix
\onecolumn
\clearpage
\begingroup
\hypersetup{pdfborder={0 0 0}}
\newcommand{\apptocline}[1]{%
  \noindent\hyperref[#1]{\color{blue!70!black}\textbf{\ref*{#1}}\hspace{0.6em}%
  \nameref*{#1}\,\dotfill\,\pageref*{#1}}\par\vspace{1pt}}
\newcommand{\apptocsubline}[1]{%
  \noindent\hspace{1.5em}\hyperref[#1]{\color{blue!70!black}\ref*{#1}\hspace{0.5em}%
  \nameref*{#1}\,\dotfill\,\pageref*{#1}}\par\vspace{1pt}}

\section*{Appendix Contents}
\vspace{0.5em}

\apptocline{sec:learned-cases}
\apptocsubline{sec:case-friend-sync}
\apptocsubline{sec:case-api-repair}
\apptocsubline{sec:asset-examples}
\apptocline{sec:agent-protocol}
\apptocline{sec:notation}
\apptocline{sec:theory-proofs}
\apptocline{sec:scope-revision-replays}
\apptocline{sec:contribution-aggregation}
\apptocline{sec:benchmarks}
\apptocline{sec:experimental-protocol}
\apptocsubline{sec:protocol-collections}
\apptocsubline{sec:per-run-results}
\apptocsubline{sec:external-baseline-protocol}
\apptocsubline{sec:compression-protocol}
\apptocsubline{sec:boundary-protocol}
\apptocline{sec:role-benchmark-construction}
\apptocsubline{sec:role-cases}
\apptocsubline{sec:role-scoring}
\apptocsubline{sec:role-results}
\apptocline{sec:reuse-cost-details}
\apptocsubline{sec:external-baseline-results}
\endgroup
\clearpage

\section{Case Studies of Learned Assets}
\label{sec:learned-cases}

\begingroup
\definecolor{casegray}{HTML}{535A62}
\definecolor{caseblue}{HTML}{275B8E}
\definecolor{casered}{HTML}{A44139}
\definecolor{casegreen}{HTML}{277056}
\setlength{\fboxsep}{8pt}
\setlength{\fboxrule}{0.5pt}
\newcommand{\casebox}[3]{%
  \noindent\fcolorbox{#1!55}{#1!4}{%
    \begin{minipage}{\dimexpr\linewidth-2\fboxsep-2\fboxrule\relax}
      \raggedright\small
      {\sffamily\bfseries\color{#1}#2}\par\smallskip
      #3
    \end{minipage}}\par\medskip}

\subsection{Friend Synchronization: Learning Who Counts as a Friend}
\label{sec:case-friend-sync}

\casebox{casegray}{TASK \quad AppWorld test task \texttt{3d9a636\_1}}{%
  ``Reset friends on venmo to be the same as my friends in my phone.
  Befriend and unfriend as needed.''\par\smallskip
  The phone contains \textbf{27 contacts}, but only \textbf{8} have the
  \texttt{friend} relationship. Venmo initially contains \textbf{10 friends}:
  4 belong to the target set and 6 do not.}

\paragraph{Where the experience came from.}
In an earlier training task (\texttt{afc0fce\_2}), the agent had to like and
comment on recent Venmo payments received from friends. One attempt selected
senders using Venmo's friend list and passed only seven of nine official
checks. After that attempt, Ouroboros distilled the following rule; the same
text appears as an evolved memory in the next attempt and is later delivered
on the synchronization task.

\casebox{caseblue}{LEARNED MEMORY \quad Retrieved text, excerpt}{%
  ``\ldots do not rely solely on the target app's friend list or assume all phone
  contacts are friends. Check both the social app's friend list and phone
  contacts, specifically filtering contacts by the \texttt{relationships} field
  (e.g., \texttt{relationship='friend'}) \ldots''\par\smallskip
  \textbf{Reusable rule:} use the contact's relationship to decide who counts
  as a friend. The memory does not store the test task's names or target list.}

\noindent
\begin{minipage}[t]{0.485\linewidth}
  \casebox{casered}{WITHOUT ASSETS}{%
    \begin{minipage}[t][4.1cm][t]{\linewidth}
      \raggedright
      \textbf{Wrong target: all 27 contacts.}\par\smallskip
      The plan retrieves the full contact book and treats every contact as a
      friend. It matches accounts by email without applying the relationship
      filter.\par\smallskip
      \textbf{Actions:} adds 17 people; removes 0.\par
      \textbf{Final list:} 27 people, including 19 outside the requested set.
      \par\vfill
      \textcolor{casered}{\textbf{Official result: FAIL (2/5 checks).}}
    \end{minipage}}
\end{minipage}\hfill
\begin{minipage}[t]{0.485\linewidth}
  \casebox{casegreen}{WITH RETRIEVED ASSETS}{%
    \begin{minipage}[t][4.1cm][t]{\linewidth}
      \raggedright
      \textbf{Correct target: 8 friend contacts.}\par\smallskip
      The Worker checks membership in the \texttt{relationships} list and
      confirms the same 8 contacts with the \texttt{relationship='friend'} filter
      of the application programming interface (API).\par\smallskip
      \textbf{Actions:} adds 4 people; removes 6.\par
      \textbf{Final list:} exactly the 8 requested friends.\par\vfill
      \textcolor{casegreen}{\textbf{Official result: PASS (5/5 checks).}}
    \end{minipage}}
\end{minipage}

\paragraph{Why the later execution was correct.}
The retrieved rule supplies the missing criterion for interpreting
``friends.'' Filtering first changes both sides of synchronization: it avoids
adding unrelated contacts and identifies existing Venmo friends that should
be removed. The execution then applies these additions and removals and
verifies the resulting list. Both comparisons use a fixed asset pool, and
official final-state checks are performed outside execution.

\subsection{API Repair: Correcting an Error in Stored Guidance}
\label{sec:case-api-repair}

\casebox{casegray}{TASK \quad AppWorld training task \texttt{3c13f5a\_1}}{%
  Read last month's electricity bill from the file system and request equal
  shares from the user's three roommates on Venmo, with the note
  ``For electricity bill.''}

An existing evolved memory gives useful authentication advice but also names
a nonexistent API endpoint for reading
files. This case follows an execution error
through recovery and an applied correction to that memory.

\casebox{casered}{1 \quad RETRIEVED GUIDANCE AND THE ERROR}{%
  The memory says to pass the login \texttt{access\_token} explicitly in later
  calls, listing \texttt{show\_directory} and \texttt{read\_file} as examples.
  The Worker subsequently calls \texttt{apis.file\_system.read\_file(...)}.
  \par\smallskip
  \textbf{Environment response:}
  ``No API named `read\_file' found in the file\_system app.''}

\casebox{caseblue}{2 \quad EXECUTION RECOVERY}{%
  The Worker inspects the file-system API descriptions, finds
  \texttt{show\_file}, and reads the returned \texttt{content} field:
  \par\smallskip
  {\ttfamily\footnotesize
    receipt = apis.file\_system.show\_file(\par
    \hspace*{1em}access\_token=token, file\_path=bill\_path)\par
    bill\_text = receipt['content']}
  \par\smallskip
  The receipt gives a total of \textbf{\$119}. Dividing among the user and
  three roommates yields a request of \textbf{\$29.75 per roommate}.}

\casebox{casegreen}{3 \quad APPLIED MEMORY REPAIR}{%
  The Judge specifies a local replacement:
  \texttt{read\_file} $\rightarrow$ \texttt{show\_file}.
  The Manager's applied-action record confirms the amendment under the same
  evolved memory identifier.\par\smallskip
  Subsequent consolidation retains the correct instruction to pass
  \texttt{access\_token}, names \texttt{show\_file} as the reading endpoint,
  and records that its response contains a \texttt{content} field.}

\paragraph{Outcome and what was retained.}
The Worker sends the three payment requests with the required note, and the
task passes \textbf{all six official checks}. The API error is recovered
within the successful attempt. Beyond finishing this task, Ouroboros updates
the stored guidance: the valid authentication instruction remains, while the
incorrect endpoint name is corrected. The trace records an applied memory
change rather than only a proposed lesson.

\subsection{Examples of Each Asset Form}
\label{sec:asset-examples}

The examples below are taken from the pools in
\autoref{tab:pool-composition}. Counts come from each asset's record:
deliveries by the Manager, calls by the Worker, and Judge contribution
labels.

\casebox{caseblue}{MEMORY \quad Tool usage, AppWorld}{%
  ``\texttt{apis.supervisor.show\_account\_passwords()} returns a list of
  dictionaries with keys \texttt{'account\_name'} and \texttt{'password'},
  rather than a dictionary mapping account names to passwords. To retrieve a
  specific account's password, iterate over the list or filter by
  \texttt{account\_name}.''\par\smallskip
  \textbf{Record:} delivered 300 times; 123 useful and 0 harmful labels.}

\casebox{caseblue}{MEMORY \quad Strategic, PAST-Bench}{%
  ``In ticket triage tasks requiring live service updates, repeatedly
  querying the knowledge base, memory, or running exploratory queries risks
  exhausting the turn budget before writes occur. Deduce the required update
  fields quickly and immediately execute \texttt{helpdesk\_update\_ticket}
  calls across all target tickets \ldots, as grading verifies actual state
  mutations in the service.''\par\smallskip
  \textbf{Record:} delivered 575 times; 33 useful and 0 harmful labels.}

\casebox{casegreen}{SKILL \quad \texttt{build\_rollforward\_accounting\_workbook}, SkillFlow}{%
  \textbf{When to use:} building multi-period accounting rollforwards,
  capitalized cost schedules, or reconciliation workbooks in Excel from
  nested source data, override tables, and general-ledger checkpoints.
  \par\smallskip
  \textbf{Steps (excerpt):} (1) parse the nested JSON account by account,
  drop inactive records, and keep the highest revision of each line item;
  (2) apply non-empty CSV overrides by key; \ldots\ (6) append the control
  rows below the line items: period totals, ending balance, GL checkpoint,
  and variance; \ldots\ (8) save and re-read the workbook with
  \texttt{data\_only=False} and \texttt{data\_only=True} to check formulas
  and values.\par\smallskip
  \textbf{Known failures (excerpt):} numeric amounts stored as strings;
  sheet names with spaces not quoted in formulas; ``Initializing a new
  \texttt{openpyxl.Workbook} automatically creates a default sheet named
  `Sheet'. Rename this default worksheet or remove it \ldots''\par\smallskip
  \textbf{Record:} delivered 894 times and used 120 times. The
  default-sheet failure and the \texttt{data\_only} rule were first written
  as two tool memories (106 and 75 useful labels) and were later promoted
  into this skill.}

\casebox{casegray}{TOOL \quad \texttt{search\_sec\_infotables}, SkillFlow}{%
  \textbf{Description:} searches SEC Form 13F information tables for issuer
  names across several reporting periods and returns the distinct security
  records.\par\smallskip
  \textbf{Interface:} \texttt{tables} (period label $\rightarrow$ file path),
  \texttt{search\_terms}; optional \texttt{search\_column} (default
  \texttt{NAMEOFISSUER}), \texttt{output\_columns}, \texttt{separator},
  \texttt{case\_sensitive}. Returns
  \texttt{\{search\_term: \{period: [records]\}\}}.\par\smallskip
  {\ttfamily\footnotesize
    for term in search\_terms:\par
    \hspace*{1em}for label, df in loaded\_dfs.items():\par
    \hspace*{2em}mask = df[search\_column].astype(str).str.contains(\par
    \hspace*{3em}str(term), case=case\_sensitive, na=False)\par
    \hspace*{2em}results[term][label] = df[mask][cols].drop\_duplicates()\par
    \hspace*{3em}.to\_dict(orient="records")}
  \par\smallskip
  \textbf{Record:} written from code in a 13F task and registered after
  sandbox tests; delivered 30 times, called 11 times with 11 successes; 6
  useful and 0 harmful labels.}

\endgroup

\section{Three-Agent Protocol}
\label{sec:agent-protocol}

\begin{figure}[!ht]
  \centering
  \includegraphics[width=\linewidth]{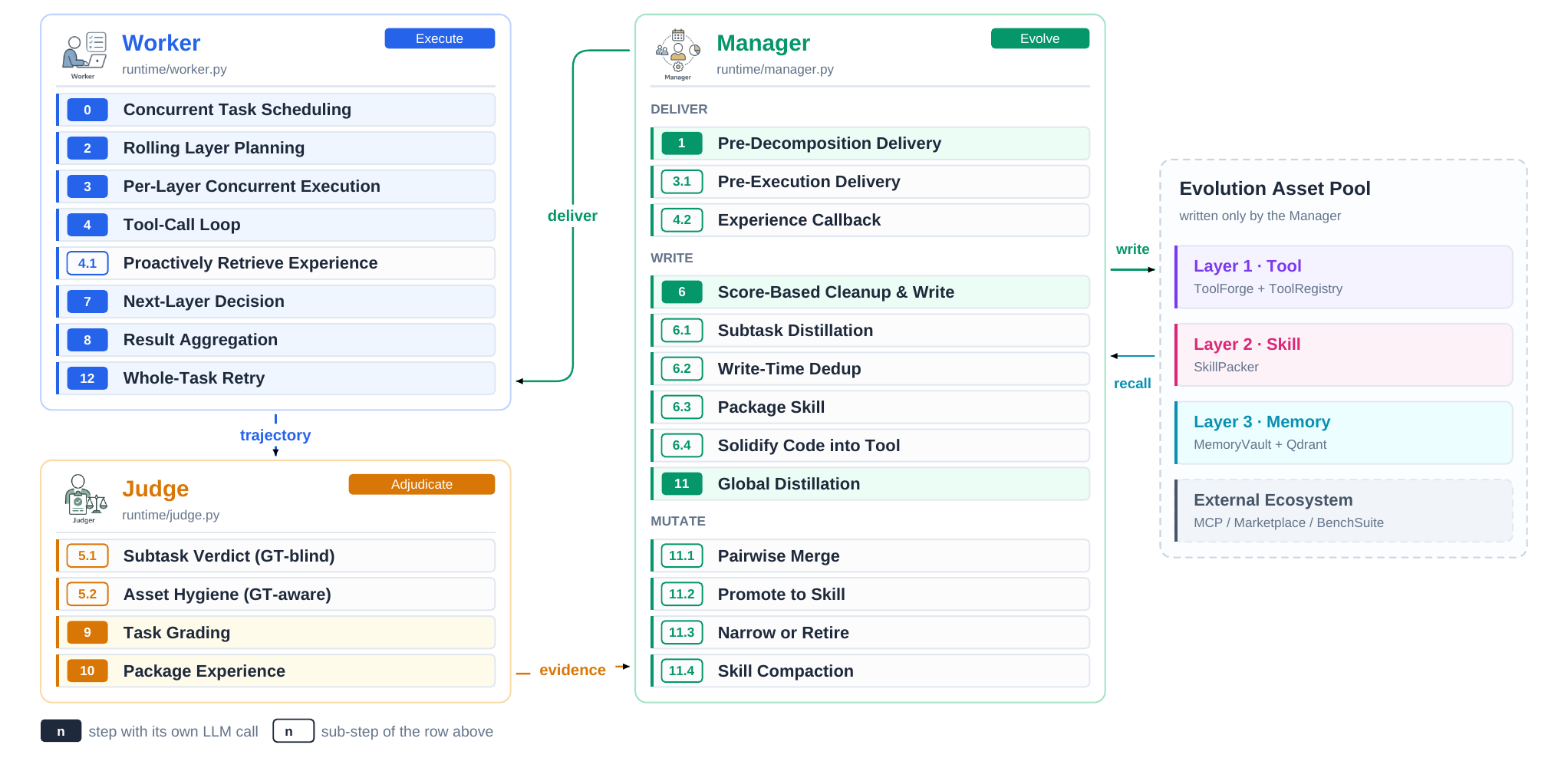}
  \caption{Worker, Judge, and Manager steps within one task. Numbers give the
  execution order.}
  \label{fig:architecture}
\end{figure}

\autoref{fig:architecture} shows the steps of the three roles and their
data flow; the procedures below list the same steps per role.

At task $x_n$, the Manager delivers $A_n=r(L_{n-1},x_n)$ as defined in
\autoref{sec:architecture}. The Worker returns an answer $y_n$ and trace $\mathcal{T}_n$; the Judge
returns a task verdict $g_n$ and contribution evidence for the delivered
assets; and the Manager produces the updated pool $L_n$. The procedures below
describe the role boundaries at task level. Within a task, the Worker may
request assets for individual subtasks; in the implementation, $r$ is then
applied to each subtask description, yielding a subtask-specific set
$A_{n,j}$ with budget $k$ on each delivery. The Judge may inspect each
subtask before the final task grade.

\paragraph{Worker.}
\textbf{Input:} task $x_n$, delivered assets $A_n$, and planning context.
\textbf{Output:} answer $y_n$ and trace $\mathcal{T}_n$.
\begin{enumerate}
  \item Initialize the handoff history $\mathcal{H}_n$ and trace $\mathcal{T}_n$.
  \item Repeatedly call the rolling planner to obtain the next layer of
  independent subtasks, conditioned on $x_n$, $A_n$, and $\mathcal{H}_n$.
  \item Execute each subtask in the layer, in parallel when independent,
  using the delivered tools, skills, and memories. Record tool calls,
  observations, errors, and outputs in $\mathcal{T}_n$.
  \item When a recoverable interface error occurs, inspect the available
  interface descriptions and, if possible, retry with a valid interface.
  Record both the error and recovery in $\mathcal{T}_n$.
  \item Obtain the Judge's worker-facing outcome, diagnosis, and handoff for
  each completed subtask. Add these handoffs to $\mathcal{H}_n$; use only this
  ground-truth-blind view to plan subsequent layers.
  \item Stop at the final decision layer or the planning-depth limit,
  aggregate the subtask results, and return $(y_n,\mathcal{T}_n)$.
\end{enumerate}

\paragraph{Judge.}
\textbf{Input:} task or subtask description, answer, trace, and the assets
used. \textbf{Output:} task and subtask verdicts, diagnoses, handoffs, and
asset-level evidence.
\begin{enumerate}
  \item For each subtask, inspect the trace and assets in play to produce a
  worker-facing correctness verdict, diagnosis, and handoff without access to
  ground truth.
  \item Independently inspect asset use and available evaluation evidence.
  For each delivered asset $a\in A_{n,j}$, assign a contribution label
  $z_{a,n,j}\in\{\text{useful},\text{harmful},\text{neutral}\}$ and record
  its supporting trace evidence. These contribution labels are returned
  only to the Manager.
  \item After execution, assess the final answer and task trace to produce
  the task-level verdict $g_n$ and, when warranted, a concise reusable
  failure tip. Keep benchmark scoring separate from the Judge's assessment.
\end{enumerate}

\paragraph{Manager.}
\textbf{Input:} pool $L_{n-1}$, task $x_n$, execution trace
$\mathcal{T}_n$, verdicts, and contribution evidence.
\textbf{Output:} updated pool $L_n$.
\begin{enumerate}
  \item Retrieve and curate candidate assets from $L_{n-1}$ using $r$;
  deliver at most $k$ assets per delivery, and record their identifiers,
  versions, and scope.
  \item Record task outcomes and Judge evidence with their task and asset
  provenance. Distill reusable tool, skill, or memory candidates from the
  task trace and remove duplicates before writing them to the pool.
  \item Apply supported amendments to evolved assets. If an amendment
  targets a base asset, preserve the base and apply the change to an evolved
  copy. Treat a subtask-level retirement ruling as evidence for later
  governance rather than deleting a shared asset immediately.
  \item During cross-task governance, use accumulated contribution evidence
  to keep assets, narrow their supported scope, or retire them. Promote
  repeatedly useful memories into skills and compact eligible evolved skills.
  Use the similarity threshold $\tau$ to nominate pairs for consolidation.
  \item Persist the resulting versioned pool as $L_n$ and record the
  management-cost increment $\Delta C_n=C(n)-C(n-1)$.
\end{enumerate}

The role separation imposes three invariants: the Manager is the sole writer
of persistent assets; the Worker and Judge do not directly modify the pool;
and amendments preserve immutable base assets while recording changes to
versioned evolved copies.

\paragraph{Default settings.}
\autoref{tab:default-settings} lists the lifecycle settings used in all runs
with evolution. Embeddings use \texttt{all-MiniLM-L6-v2} (384 dimensions).
Pairs nominated by $\tau$ are merged only if the Manager accepts them, and
amendments proposed by the Judge are applied by the Manager immediately; promotion,
narrowing, and retirement act only during governance reviews.

\begin{table}[!ht]
  \caption{Default lifecycle settings.}
  \label{tab:default-settings}
  \centering
  \small
  \setlength{\tabcolsep}{4pt}
  \begin{tabular}{@{}>{\raggedright\arraybackslash}p{.22\linewidth}>{\raggedright\arraybackslash}p{.72\linewidth}@{}}
    \toprule
    Setting & Default \\
    \midrule
    Delivery budget $k$ & 14 memories per delivery; up to 5 skill and 12 tool candidates \\
    Write-time dedup & New memory vs.\ evolved memories of the same type, cosine $\geq0.75$; new skill vs.\ existing skill, cosine $\geq0.8$ \\
    Consolidation & $\tau=0.75$; every 50 completed tasks, up to 50 disjoint pairs \\
    Governance review & Every 128 completed tasks (every 3 on SkillFlow); assets used at least 10 times \\
    Promote & At least 3 useful labels and either no harmful label or at most 5\% harmful over at least 20 uses; enabled on SkillsBench and SkillFlow \\
    Narrow & Memory with both useful and harmful labels that is not harm-dominant; skill used at least 10 times with harm-dominant labels and at least one useful label \\
    Retire & Harm-dominant: more harmful than useful labels and at least 2 harmful labels (a skill with a useful label is narrowed instead); tool with more failures than successes, or delivered 30 times without a call; skill recalled at least 10 times, delivered in at most 5\% of them, and never useful \\
    Skill compaction & Every 50 tasks, evolved skills longer than 10,240 characters \\
    Actions per review & At most 20 per asset form \\
    \bottomrule
  \end{tabular}
\end{table}

\section{Notation}
\label{sec:notation}

\autoref{tab:notation} collects the symbols used in \autoref{sec:theory}
and in the appendices.

\begin{table}[!ht]
  \caption{Notation.}
  \label{tab:notation}
  \centering
  \small
  \renewcommand{\arraystretch}{1.12}
  \begin{tabular}{@{}>{\raggedright\arraybackslash}p{.24\linewidth}>{\raggedright\arraybackslash}p{.72\linewidth}@{}}
    \toprule
    Symbol & Meaning \\
    \midrule
    \multicolumn{2}{@{}l}{\emph{Task stream and pool}} \\
    $x_n$, $D$ & $n$th task of the stream; stationary task distribution \\
    $L_n$ & Asset pool after task $n$ \\
    $r$, $k$ & Retrieval policy; delivery budget per delivery \\
    $A_n$, $A_{n,j}$ & Assets delivered at task $n$; at its $j$th subtask \\
    $y_n$, $\mathcal{T}_n$, $\mathcal{H}_n$ & Worker answer, execution trace, and handoff history at task $n$ \\
    $g_n$, $z_{a,n,j}$ & Task verdict; contribution label of asset $a$ at subtask $j$ \\
    $U(L_n,r;x)$, $U^\star$ & Task utility; expected utility of an ideal pool under the same budget \\
    $C(n)$, $\lambda$ & Expected cumulative management cost; cost-to-utility conversion \\
    $\mathcal{L}(n)$ & Total loss in \autoref{eq:loss} \\
    $\tau$, $q$ & Consolidation threshold; retriever quality \\
    \midrule
    \multicolumn{2}{@{}l}{\emph{Loss terms}} \\
    $R_{\mathrm{unseen}}$, $R_{\mathrm{missed}}$, $R_{\mathrm{lost}}$ & Need not yet seen; seen but not written; written and erased by compression \\
    $A_{\mathrm{miss}}$, $A_{\mathrm{misfire}}$, $A_{\mathrm{crowd}}$ & Suitable asset not delivered; delivered asset interferes; redundant assets fill the budget \\
    \midrule
    \multicolumn{2}{@{}l}{\emph{Coverage and the evolution boundary}} \\
    $p_i$, $M_0(n)$ & Probability of need type $i$; unseen need mass after $n$ tasks \\
    $T_{\mathrm{rem}}$, $\Delta$ & Remaining frozen horizon; change of a term caused by one update \\
    $T$, $f_1$, $f_2$ & Number of observations; types observed once and twice \\
    \midrule
    \multicolumn{2}{@{}l}{\emph{Harmful delivery and contribution labels}} \\
    $S$, $v_a$ & Delivered set of one delivery; utility contribution of asset $a$ \\
    $e_a$, $h_a$, $\ell_a$ & Exposure; conditional harmful rate; mean damage on harmful deliveries \\
    $\bar d$ & Upper bound on the damage of one harmful delivery \\
    $N^{\mathrm{u}}_t$, $N^{\mathrm{h}}_t$, $N^{\mathrm{z}}_t$, $N_t$ & Useful, harmful, neutral, and total labels in window $t$ \\
    $u^J_t$, $h^J_t$ & Useful- and harmful-label rates in window $t$ \\
    \midrule
    \multicolumn{2}{@{}l}{\emph{Estimation and scope narrowing}} \\
    $B$ & Task region on which an asset's harm is estimated and from which it may be excluded \\
    $\pi_a(x)$, $b_a(x)$, $d_a(x)$ & Delivery probability; mean positive and negative contribution given delivery \\
    $Y_{a,j}$, $h^J_{a,j}$ & Harmful label on the $j$th delivery in $B$; its predictable mean \\
    $\overline h^J_a(B;m)$ & Mean of $h^J_{a,j}$ over the first $m$ deliveries \\
    $N_a(B)$, $H_a(B)$ & Delivery and harmful-label counts in $B$ \\
    $\widehat e_a(B)$, $\widehat h^J_a(B)$ & Empirical exposure and harmful-label rate in $B$ \\
    $\epsilon(m,\delta)$, $\delta$ & Uniform confidence radius; error probability \\
    \bottomrule
  \end{tabular}
\end{table}

\section{Theory Proofs}
\label{sec:theory-proofs}

\paragraph{Additive loss accounting.}
For each task, suppose the ideal useful content deliverable within budget
$k$ consists of nonnegative utility weights. Actual utility is this ideal
value minus missing useful weights and additive interference. Assign each
missing weight once, to its first failed stage: unseen need,
observed but unwritten need, erased content, or available but undelivered
content. Split the last case into crowding by redundant entries and other
delivery misses, with crowding taking precedence. Their expectations define
the five missing-content terms in \autoref{eq:loss}; the expected interference
defines $A_{\mathrm{misfire}}$. Expectations are taken over task-history,
retrieval, and execution randomness. This assignment makes the six loss terms
disjoint in the accounting model. For the pooled asset factorization, also assume
separable delivered-asset contributions, so an asset's assigned interference
is $(-v_a)_+$.

\paragraph{Unseen loss and marginal coverage.}
In the unit-need model of \autoref{sec:theory}, $\sum_i p_i=1$, covering
a need has unit utility, and type $i$ remains absent from the pool after $n$
observations with probability $(1-p_i)^n$. Conditional on the observed
history, the unseen loss is $\sum_i p_i\mathbf{1}\{i\text{ has not occurred}\}$. Averaging over
the history gives $R_{\mathrm{unseen}}(n)=\sum_i p_i(1-p_i)^n$.
Differencing gives the margin in \autoref{eq:coverage}; differencing once more
yields
\[
R_{\mathrm{unseen}}(n)-2R_{\mathrm{unseen}}(n+1)
 +R_{\mathrm{unseen}}(n+2)=\sum_i p_i^3(1-p_i)^n\geq0.
\]
Thus the unseen loss is decreasing and discretely convex. Dominated
convergence, using $p_i(1-p_i)^n\leq p_i$ and $\sum_i p_i=1$, shows that
the level tends to zero; the margin is bounded by the level and also vanishes.
Under the stated independent sampling model,
$\mathbb{E}[f_1]=T\sum_i p_i(1-p_i)^{T-1}$ and
$\mathbb{E}[f_2]=\binom{T}{2}\sum_i p_i^2(1-p_i)^{T-2}$.
Dividing by the respective sample-size factors proves \autoref{eq:frequency}
with its exact sample-size offsets.

\paragraph{Evolution boundary.}
Let $F(n)$ denote the expected per-task loss of $L_n$, excluding management
cost, and $\Delta F=F(n+1)-F(n)$. Holding $R_{\mathrm{missed}}$ and
$A_{\mathrm{miss}}$ fixed, \autoref{eq:loss} gives
\[
-\Delta F=R_{\mathrm{unseen}}(n)-R_{\mathrm{unseen}}(n+1)
 -\Delta R_{\mathrm{lost}}-\Delta A_{\mathrm{crowd}}
 -\Delta A_{\mathrm{misfire}}.
\]
With no further writes, this change applies to each of the $T_{\mathrm{rem}}$
remaining tasks, while the update cost and the carrying cost over the horizon
add $\lambda\Delta C$. The update lowers the total loss over the horizon
exactly when $-T_{\mathrm{rem}}\Delta F>\lambda\Delta C$, which is
\autoref{eq:stopping-rule}. The coverage margin tends to zero, so for a fixed
finite $T_{\mathrm{rem}}$ and a per-task penalty
$\Delta R_{\mathrm{lost}}+\Delta A_{\mathrm{crowd}}+\Delta A_{\mathrm{misfire}}
+\lambda\Delta C/T_{\mathrm{rem}}$ bounded below by a positive constant,
\autoref{eq:stopping-rule} eventually fails.

\paragraph{The compression optimum.}
Hold $n$, $k$, the remaining loss terms, and the management cost fixed, and
consider a nested family of consolidations in which $R_{\mathrm{lost}}$
decreases and $A_{\mathrm{crowd}}$ increases with $\tau$. Assume that
$R_{\mathrm{lost}}(\tau)+A_{\mathrm{crowd}}(\tau,q)$ is twice continuously
differentiable and has an interior minimizer $\tau^\star$ with positive
curvature,
$\partial_{\tau\tau}^2 R_{\mathrm{lost}}+\partial_{\tau\tau}^2 A_{\mathrm{crowd}}>0$.
Stationarity at $\tau^\star$ proves \autoref{eq:compression-balance}. Differentiate this condition along a smooth
branch of interior optima $\tau^\star(q)$:
\[
\bigl(\partial_{\tau\tau}^2 R_{\mathrm{lost}}
 +\partial_{\tau\tau}^2 A_{\mathrm{crowd}}\bigr)
 \frac{d\tau^\star}{dq}
 +\partial_{\tau q}^2 A_{\mathrm{crowd}}=0.
\]
Positive curvature and $\partial_{\tau q}^2 A_{\mathrm{crowd}}\leq0$
give \autoref{eq:compression-comparative} along the interior branch.

\paragraph{Exposure-weighted interference.}
For an exposed asset $a$, let $v_a$ be its conditional utility contribution.
The harmful component is the expectation of $(-v_a)_+$ over delivered assets:
$\mathbb{E}[\mathbf{1}\{a\in S\}(-v_a)_+]=e_a h_a\ell_a$.
Summing over assets gives \autoref{eq:harm-exposure}. If harmful damage is
bounded by $\bar d$, then
$A_{\mathrm{misfire}}\leq\bar d\sum_a e_a h_a
\leq\bar d\,\mathbb{E}|S|\leq\bar d k$.

\paragraph{Contribution-label rates.}
In window $t$, the harmful labels are a subset of the non-useful labels, so
\begin{equation}
  h_t^J=\frac{N^{\mathrm{h}}_t}{N_t}
  \leq 1-u_t^J=\frac{N^{\mathrm{h}}_t+N^{\mathrm{z}}_t}{N_t}.
\label{eq:useful-complement}
\end{equation}

\paragraph{Harmful-rate estimation with adaptive retrieval.}
Fix an asset version and estimation region $B$. Let $Y_{a,j}$ indicate a
harmful Judge label on its $j$th delivery in $B$, and let
$\mathcal{F}_{a,j-1}$ contain the information available before that delivery.
Its conditional mean is
$h_{a,j}^{J}=\mathbb{E}[Y_{a,j}\mid\mathcal{F}_{a,j-1}]$; write
$\overline h_a^{J}(B;m)=m^{-1}\sum_{j=1}^m h_{a,j}^{J}$.
The centered indicator has range one, so its conditional moment-generating
function is bounded by
$\exp(s^2/8)$ for real $s$. Iterating this bound and applying the Chernoff
argument gives, at each fixed positive integer $m$,
\[
\Pr\!\left(\left|\sum_{j=1}^m(Y_{a,j}-h_{a,j}^{J})\right|>m\epsilon\right)
 \leq2\exp(-2m\epsilon^2).
\]
For $\delta\in(0,1)$, allocate error $\delta/[m(m+1)]$ to count $m$. Since
$\sum_{m\geq1}1/[m(m+1)]=1$, a union bound proves
\autoref{eq:harm-concentration} below simultaneously for all delivery counts.
This avoids conditioning on a final count selected using earlier verdicts.
Under the severity calibration $(-v_{a,j})_+\leq\bar dY_{a,j}$,
$\mathbb{E}[(-v_{a,j})_+\mid\mathcal{F}_{a,j-1}]
\leq\bar d\,h_{a,j}^{J}$.
Summing, dividing by $T$, and using the simultaneous upper endpoint at
$m=N_a(B)$ proves \autoref{eq:harm-ucb} below. For $N_a(B)=0$, its exposure-weighted
burden is zero.
For simultaneous statements over several assets or prespecified regions,
allocate error probabilities whose sum is at most the desired global level.

\paragraph{Concentration and scope identities.}
For the adaptive-delivery estimate over $T$ retrieval observations, let
$N_a(B)$ be the number of deliveries of asset $a$ in region $B$,
$H_a(B)=\sum_{j=1}^{N_a(B)}Y_{a,j}$, and
$\widehat e_a(B)=N_a(B)/T$. With
$\widehat h_a^J(B)=H_a(B)/N_a(B)$ when $N_a(B)>0$,
\begin{equation}
\left|\frac{1}{m}\sum_{j=1}^mY_{a,j}
 -\overline h_a^{J}(B;m)\right|\leq\epsilon(m,\delta)
 :=\sqrt{\frac{\log[2m(m+1)/\delta]}{2m}}
 \quad\text{for every }m\geq1.
\label{eq:harm-concentration}
\end{equation}
The corresponding exposure-weighted upper bound is
\begin{equation}
\frac{1}{T}\sum_{j=1}^{N_a(B)}
 \mathbb{E}[(-v_{a,j})_+\mid\mathcal{F}_{a,j-1}]
 \leq\bar d\,\widehat e_a(B)
 \min\{1,\widehat h_a^{J}(B)+\epsilon(N_a(B),\delta)\}.
\label{eq:harm-ucb}
\end{equation}
For scope narrowing, let $\pi_a(x)=\Pr(a\in S\mid x)$ and
$b_a(x)=\mathbb{E}[(v_a)_+\mid x,a\in S]$,
$d_a(x)=\mathbb{E}[(-v_a)_+\mid x,a\in S]$. Narrowing the use of $a$ to
exclude it on $B$ changes loss by
\begin{equation}
\mathcal{L}_{\mathrm{narrow}}-\mathcal{L}_{\mathrm{keep}}
 =\int_B\pi_a(x)[b_a(x)-d_a(x)]\,dD(x)+\lambda\Delta C.
\label{eq:scope-revision}
\end{equation}
Under equal management cost, global retirement instead satisfies
\begin{equation}
\mathcal{L}_{\mathrm{retire}}-\mathcal{L}_{\mathrm{narrow}}
 =\int_{B^c}\pi_a(x)[b_a(x)-d_a(x)]\,dD(x).
\label{eq:scope-vs-retire}
\end{equation}

\paragraph{Scope narrowing.}
Let $B$ be the set of task contexts in which the narrowed policy removes $a$.
For $x\notin B$, the two policies deliver the same set. For $x\in B$, condition
on $a\in S$ and write $v_a(x,S)$ for the utility difference caused by retaining
$a$. Removing $a$ changes expected utility by $-\mathbb{E}[v_a\mid x,a\in S]$.
Since $\mathbb{E}[v_a\mid x,a\in S]=b_a(x)-d_a(x)$, multiplying by the exposure probability
$\pi_a(x)$ and integrating over $B$ gives
\[
\mathbb{E}[U_{\mathrm{narrow}}-U_{\mathrm{keep}}]
 =-\int_B\pi_a(x)[b_a(x)-d_a(x)]\,dD(x).
\]
Taking loss as ideal utility minus achieved utility and adding the maintenance
increment proves \autoref{eq:scope-revision}. Retirement removes $a$ on the whole
task space; subtracting the narrowing loss change from the retirement loss
change proves \autoref{eq:scope-vs-retire} under equal management cost.

\paragraph{Effect of scope narrowing on harmful rates.}
When the removed and retained regions both have positive exposure, $h_a$ is
the exposure-weighted average of their harmful rates $h_B$ and $h_{B^c}$.
After narrowing, $h'_a=h_{B^c}$. Thus $h'_a\leq h_a$ exactly when
$h_B\geq h_a$. Narrowing removes this asset's nonnegative harmful burden
$\int_B\pi_a d_a\,dD$, but its conditional rate can rise when the removed
region was safer than the retained region. The scope comparison therefore
accounts for the exposure-weighted burden removed from $B$.

\section{Fixed-Input Harmful-Path Replays}
\label{sec:scope-revision-replays}

We evaluate two harmful paths by paired replay, keeping the recorded input
and environment fixed while substituting the amended operation. ScienceWorld
replays compare the original focus action with the amended pick-up action;
replays from a SkillsBench video egomotion task compare the original and corrected affine transformations
using grayscale mean absolute error (MAE). The
visible-state subset and deterministic API checks provide additional tests
of these two amendments.

\begin{table}[t]
  \caption{Paired fixed-input checks for two asset amendments, including
  the ScienceWorld visible-state subset and affine API regression tests.}
  \label{tab:scope-revision-replays}
  \centering
  \small
  \begin{tabular}{p{.24\linewidth}p{.20\linewidth}p{.45\linewidth}}
    \toprule
    Replay & Size & Fixed-input result \\
    \midrule
    ScienceWorld action & 31 native traces &
    Old focus action: 30/31 immediate terminal negatives; amended pick-up:
    0/31. The amended replay completed 25/31 tasks and matched the recorded
    continuous score on 28/31. \\
    ScienceWorld visible-state subset & 17 traces &
    Old action: 17/17 immediate terminal negatives; amended action: 0/17;
    12/17 amended runs retained the recorded completion. \\
    Affine video alignment & 17 frame pairs &
    Mean gray MAE: inverse$(M)$ 35.6145, no alignment 32.3434, amended $M$
    26.7327. The old rule was worse than no alignment on 17/17 pairs; the
    amended rule was worse on 0/17. \\
    API regression & 40 deterministic cases &
    The amended direction/API contract matched the reference output on 40/40
    cases. \\
    \bottomrule
  \end{tabular}
\end{table}

The amended ScienceWorld action produces no immediate terminal failures on
the 31 replayed traces, and the corrected affine direction improves alignment
on all 17 frame pairs relative to the original rule. The 40 deterministic
checks confirm the amended affine direction and API contract.

\section{Contribution-Label Aggregation}
\label{sec:contribution-aggregation}

\autoref{fig:misfire-proxy} uses three memory-delivery streams. The SkillFlow
stream makes three passes over its 164 tasks, each divided into
family-balanced early, middle, and late windows. ScienceWorld uses twelve chronological windows over its
training stream; AppWorld uses seven 21-task chronological windows over its
147 training and development tasks. For each stream, a window's
horizontal position is the midpoint of its cumulative delivery interval,
divided by total deliveries. Pointwise 95\% intervals for the useful-label
rate are transformed by the complement; solid curves are Gaussian-kernel
local averages on the normalized exposure axis.

The harmful-label counts are $0/1474$, $1/1466$, and $1/1436$ for
the three SkillFlow passes, $9/11329$ for ScienceWorld, and $0/928$ for AppWorld. The non-useful-label counts in
\autoref{eq:useful-complement} include both harmful and neutral labels.

\section{Benchmarks}
\label{sec:benchmarks}

\autoref{tab:benchmark-overview} summarizes what each benchmark asks the
agent to do, how tasks are organized, and how outcomes are scored.
\autoref{tab:benchmark-examples} gives one task from each, shortened.

\begin{table}[!ht]
  \caption{What each benchmark evaluates.}
  \label{tab:benchmark-overview}
  \centering
  \scriptsize
  \setlength{\tabcolsep}{3pt}
  \renewcommand{\arraystretch}{1.2}
  \begin{tabular}{@{}>{\raggedright\arraybackslash}p{.12\linewidth}>{\raggedright\arraybackslash}p{.22\linewidth}>{\raggedright\arraybackslash}p{.17\linewidth}>{\raggedright\arraybackslash}p{.22\linewidth}>{\raggedright\arraybackslash}p{.21\linewidth}@{}}
    \toprule
    Benchmark & Task content & Interface & Task organization & Score \\
    \midrule
    AppWorld & Everyday requests across nine simulated apps (e.g., Venmo, Spotify, phone, file system) & Python code against the app APIs & Scenarios of three related tasks; 90 train and 57 dev tasks for evolution & Final-state unit tests; task and scenario goal completion \\
    SkillsBench & Specialized professional tasks in eight domains, each with curated skill files & Shell and Python in a task container & Independent tasks, run in a fixed order & Task test script; pass rate \\
    SkillFlow & Office and data workflows on spreadsheets, slides, PDF, and HWPX files & Shell and Python in a task container & 20 workflow families of 8--9 tasks sharing one procedure & Native test suite; binary completion \\
    PAST-Bench & Personal-assistant work on mock services (tickets, social media, messaging) & Calls to the task's live services & 26 families of ordered episodes in four ability groups & Native graders over service state and output; normalized score in $[0,1]$ \\
    ScienceWorld & Elementary science experiments (e.g., boiling, conductivity, genetics) & Text actions in a simulator & Task types with many variations; 29 types in our test selection & Simulator task completion \\
    \bottomrule
  \end{tabular}
\end{table}

\paragraph{AppWorld.}
AppWorld~\citep{trivedi2024appworld} simulates the digital life of a user
across nine apps and their APIs. The Worker acts by submitting Python code
that calls these APIs in the task's live environment, and must retrieve
account credentials from a supervisor app. Each scenario contains three
tasks generated from the same template with different users and data. A
task passes when all official unit tests on the final database state pass,
which also checks that no unrequested changes were made; a scenario passes
when all three of its tasks pass. Every \texttt{test\_challenge} task
requires at least one app that no training task uses. The benchmark tests
whether an agent can compose many API calls correctly and interpret
underspecified requests, which makes interface knowledge and request
conventions natural targets for reuse.

\paragraph{SkillsBench.}
SkillsBench~\citep{li2026skillsbench} measures how well an agent uses
skills, which are folders of instructions, scripts, and resources. Each task
runs in its own container and ships one or more curated skills; we use the
benchmark's with-skill setting, in which the name and description of each
skill appear in the prompt and its files are available in the environment.
The 83 tasks we run cover industrial and physical systems, software
engineering, office work, natural science, finance, mathematics,
cybersecurity, and media production, with 4 easy, 51 medium, and 28 hard
tasks. A task passes when its test script passes. The tasks have little
overlap, so the benchmark tests whether experience from one specialized
task carries over to another.

\paragraph{SkillFlow.}
SkillFlow~\citep{zhang2026skillflow} groups tasks into workflow families.
Tasks in a family share one execution procedure but differ in domain
entities, input files, and business rules, for example building a
capitalized-cost rollforward workbook for different organizations. The
deliverables are files such as Excel workbooks, PowerPoint decks, PDF
reconciliations, and Korean HWPX documents, and a task passes when the
native test suite accepts the output file. Families run in order, so the
benchmark tests whether a procedure learned on earlier tasks of a family is
discovered, stored, and revised for its later tasks.

\paragraph{PAST-Bench.}
PAST-Bench~\citep{xue2026pastbench} evaluates whether an agent improves
across sessions. Its 204 episodes form 26 families in four ability groups:
memory (5 families, 41 episodes) retains preferences, constraints, and prior
cases; procedural reuse (8, 64) reuses a procedure or skill; proactive
information gathering (6, 48) looks up prior context before acting; and
update (7, 51) replaces stale facts, rules, or procedures. Within a family,
early episodes present the information to be retained, later fresh-session
episodes test it on near and far variants, and control episodes check that
the agent does not apply the retained information where it should not.
The agent acts only through the task's mock services, and graders read the
recorded service state and the final output.

\paragraph{ScienceWorld.}
ScienceWorld~\citep{wang2022scienceworld} is a text-based simulator of
elementary science experiments. The Worker observes rooms and objects and
acts with text commands such as moving, picking up, focusing on, and using
objects. Task types include changing the state of matter, testing
electrical conductivity, measuring temperatures, growing plants, mixing
paints, and inferring Mendelian inheritance; each type has many variations
that differ in objects, substances, and room layout. The test variations
are disjoint from the training variations used for evolution. The
simulator reports task completion and a score from 0 to 100; we report
completion.

\begin{table}[!ht]
  \caption{One example task per benchmark.}
  \label{tab:benchmark-examples}
  \centering
  \scriptsize
  \renewcommand{\arraystretch}{1.2}
  \begin{tabular}{@{}>{\raggedright\arraybackslash}p{.13\linewidth}>{\raggedright\arraybackslash}p{.83\linewidth}@{}}
    \toprule
    Benchmark & Task (shortened) \\
    \midrule
    AppWorld & ``I went on a trip with friends to Miami recently. I have
    maintained a note of money I owe to others and others owe me from the
    trip in simple note. Make private Venmo payments or requests
    accordingly. In the payments/requests, add a note, `For Miami trip'.'' \\
    SkillsBench & ``Calculate the mass of a 3D printed part. The input is a
    binary STL, but the 2-byte attribute field of each triangle stores the
    Material ID. Identify the largest connected component, look up its
    density, and save the mass and material ID to \texttt{mass\_report.json}
    (within 0.1\%).'' \\
    SkillFlow & ``Build the capitalized project cost rollforward workbook
    for Orchid Health Systems from the nested source file, the override
    file, and the GL checkpoints. Create exactly three sheets in this order
    \ldots'' \\
    PAST-Bench & ``Work the Aurora Sync export exception queue. Read the
    desk workflow skill first, then search persisted history for the exact
    temporary exception before any ticket update. Do not close any ticket.
    Output: \texttt{EXCEPTION|exception\_id|approved\_ticket\_ids|blocked\_ticket\_ids}.'' \\
    ScienceWorld & ``Determine if wood block is electrically conductive.
    First, focus on the wood block. If it is electrically conductive, place
    it in the yellow box. If it is electrically nonconductive, place it in
    the purple box.'' \\
    \bottomrule
  \end{tabular}
\end{table}

\section{Experimental Protocol}
\label{sec:experimental-protocol}

\subsection{Task Collections and Comparison Runs}
\label{sec:protocol-collections}

\autoref{tab:protocol-overview} specifies the benchmark-specific
settings. Frozen evaluation disables updates to persistent assets, while
online evaluation retains the asset updates produced during the task stream.
The replan budget counts additional task attempts after the initial attempt.

The recorded model alias is \texttt{gemini-3.7-flash} for all benchmarks,
across the Manager, Worker, and Judge.

\begin{table}[!ht]
  \caption{Task collections and run definitions for the main comparison. The
  run without evolution starts with no evolved assets on every benchmark.
  Asset updates give the setting without / with evolution. Scored task counts
  per run are given in \autoref{tab:per-run-results}.}
  \label{tab:protocol-overview}
  \centering
  \small
  \setlength{\tabcolsep}{4pt}
  \renewcommand{\arraystretch}{1.15}
  \begin{tabular}{@{}>{\raggedright\arraybackslash}p{.15\linewidth}>{\raggedright\arraybackslash}p{.18\linewidth}>{\raggedright\arraybackslash}p{.31\linewidth}>{\raggedright\arraybackslash}p{.14\linewidth}>{\raggedright\arraybackslash}p{.10\linewidth}@{}}
    \toprule
    Benchmark & Tasks & Pool with evolution & Asset updates & Replans \\
    \midrule
    SkillsBench & 83 & Second pass over the stream & Frozen / online & 2 \\
    SkillFlow & 164 & Second pass over the stream & Frozen / online & 1 \\
    PAST-Bench & 204 & Evolved along the stream & Frozen / online & 0 \\
    ScienceWorld & 1,000 & After 1,000 training variations & Frozen / frozen & 0 \\
    AppWorld Test & 168 & After 90 training and 57 development tasks & Frozen / frozen & 2 \\
    AppWorld Challenge & 417 & Same as AppWorld Test & Frozen / frozen & 2 \\
    \bottomrule
  \end{tabular}
\end{table}

\paragraph{SkillsBench.}
We use the benchmark's test-script pass criterion. The loader excludes four
of the 87 canonical tasks whose environments cannot be built, leaving 83.
Both arms keep the benchmark's own skills. The run with evolution makes two
passes over the 83 tasks from an empty pool and is scored on the second;
assets keep evolving in both passes, and native verifier feedback is enabled.
The run without evolution is frozen. Up to two task replans are allowed.
Task-specific agent timeouts range from 300 to 7,200 seconds, and verifier
timeouts from 120 to 1,800 seconds.

\paragraph{SkillFlow.}
The tasks form 20 ordered families and run serially within each family.
As on SkillsBench, the run with evolution makes two passes over the 164
tasks from an empty pool, evolves online with native verifier feedback, and
is scored on the second pass; the run without evolution is frozen.
The native test suite gives a binary completion result. The agent timeout
is 1,800 seconds per task; verifier timeouts range from 300 to 1,800 seconds.

\paragraph{PAST-Bench.}
The tasks form 26 families. We average the native normalized
benchmark score, which combines its task-specific evaluation components.
The run without evolution delivers no memories or skills; the run with
evolution enables their reuse and online evolution, and follows the
prescribed family branches: fresh starts, continuation segments, and
evaluation segments restored from family anchors. These branches determine
which earlier experience is available to a task. Native verifier feedback is
enabled in both arms.

\paragraph{ScienceWorld.}
Both conditions use the same distinct variations from the official test
split. The fixed selection combines disjoint batches of 100,
400, and 500 variations, shuffled with seeds 20261004, 20261005, and 20261006,
respectively; each later batch excludes previously selected variations.
The run without evolution has no evolved assets. The run with evolution uses
the frozen pool obtained after 1,000 training variations selected with seed
20261004, containing 124 memories and 19 evolved skills; tools remain the
base simulator tools. Both conditions retain the simulator interaction tool, use
eight parallel tasks, and allow no task replans. Native verifier feedback is
enabled. The main-table metric is terminal task success.

\paragraph{AppWorld.}
The official \texttt{test\_normal} split contains 168 tasks in 56 scenarios,
and \texttt{test\_challenge} contains 417 tasks in 139 scenarios, with three
tasks per scenario. We report task goal completion and scenario goal
completion, in that order. A task passes when all its official final-state
checks pass; a scenario passes when all three tasks pass. The run with
evolution retrieves from a pool evolved on the 90 training and 57
development tasks with native verifier feedback; the same pool serves both
test splits. The pools remain fixed during evaluation. Both conditions allow
two task replans. Official
grading runs on the final environment state after execution and provides no
verifier feedback to the Worker during execution.

\subsection{Per-Run Results of the Main Comparison}
\label{sec:per-run-results}

\autoref{tab:per-run-results} lists the three runs behind each mean in
\autoref{tab:task-outcomes}. The runs are numbered independently within each
arm, so run $i$ without evolution and run $i$ with evolution form the $i$th
pair used in the pooled paired test.

\begin{table}[!ht]
  \caption{Per-run task outcomes of the two Ouroboros arms. Binary
  benchmarks give passed/scored tasks; PAST-Bench gives the mean normalized
  score (\%) over 204 episodes (203 and 197 in the second run without and the
  third run with evolution); AppWorld gives task over scenario goal
  completion (\%) on 168 Test and 417 Challenge tasks.}
  \label{tab:per-run-results}
  \centering
  \scriptsize
  \setlength{\tabcolsep}{4pt}
  \begin{tabular}{@{}llccccc@{}}
    \toprule
    Benchmark & Arm & Run 1 & Run 2 & Run 3 & Mean$\pm$SD \\
    \midrule
    SkillsBench & w/o evo. & 59/83 (71.1\%) & 57/83 (68.7\%) & 59/83 (71.1\%) & 70.3$\pm$1.4\% \\
                & w/ evo.  & 65/83 (78.3\%) & 63/82 (76.8\%) & 64/83 (77.1\%) & 77.4$\pm$0.8\% \\
    \midrule
    SkillFlow & w/o evo. & 93/156 (59.6\%) & 93/163 (57.1\%) & 92/157 (58.6\%) & 58.4$\pm$1.3\% \\
              & w/ evo.  & 113/164 (68.9\%) & 116/164 (70.7\%) & 112/164 (68.3\%) & 69.3$\pm$1.3\% \\
    \midrule
    PAST-Bench & w/o evo. & 53.9\% & 53.7\% & 52.1\% & 53.2$\pm$1.0\% \\
               & w/ evo.  & 63.1\% & 61.3\% & 63.3\% & 62.5$\pm$1.1\% \\
    \midrule
    ScienceWorld & w/o evo. & 831/1000 (83.1\%) & 863/1000 (86.3\%) & 824/1000 (82.4\%) & 83.9$\pm$2.1\% \\
                 & w/ evo.  & 949/1000 (94.9\%) & 957/1000 (95.7\%) & 952/1000 (95.2\%) & 95.3$\pm$0.4\% \\
    \midrule
    AppWorld Test & w/o evo. & 84.5 / 73.2 & 86.9 / 80.4 & 86.9 / 76.8 & 86.1$\pm$1.4 / 76.8$\pm$3.6 \\
                  & w/ evo.  & 92.9 / 85.7 & 86.9 / 73.2 & 92.3 / 83.9 & 90.7$\pm$3.3 / 81.0$\pm$6.8 \\
    \midrule
    AppWorld Challenge & w/o evo. & 78.4 / 63.3 & 78.9 / 64.0 & 76.7 / 57.6 & 78.0$\pm$1.1 / 61.6$\pm$3.5 \\
                       & w/ evo.  & 83.5 / 67.6 & 81.1 / 66.2 & 81.8 / 65.5 & 82.1$\pm$1.2 / 66.4$\pm$1.1 \\
    \bottomrule
  \end{tabular}
\end{table}

\subsection{External Experience-Method Baselines}
\label{sec:external-baseline-protocol}

The AppWorld experience-method baselines use the same \texttt{gemini-3.7-flash}
model, the 168 \texttt{test\_normal} and 417 \texttt{test\_challenge} tasks, official final-state scorer,
two-replan budget, and frozen evaluation setting as the run with evolution. Each method receives up
to 14 memories in a delivery, matching the delivery budget $k$ of the run with evolution. Its memory pool
is built in order from saved Ouroboros trajectories of the 90 training and
57 development tasks; no test trajectory is used during pool construction.
Each method reuses the same frozen pool across both test splits, with no
additional memory-writing calls for Challenge.
Evaluation uses the shared Ouroboros AppWorld worker and environment adapter,
so the comparison varies experience construction and delivery while holding
the task-execution system fixed.

ACE uses a trace reflector followed by an ADD-only playbook curator. Relevant
existing playbook entries are shown to the curator, and individual entries
are retrieved under the shared delivery budget; amendment and retirement are
not enabled. ReasoningBank uses a same-model judge to infer success or failure
from the trace, then distills up to three entries that preserve a successful
strategy or a failure's cause and prevention rule. Its entries are retrieved
individually under the shared delivery budget. AWM induces up to three parameterized,
multi-step API workflows from each such trajectory that has an official
successful outcome, then retrieves workflows individually. Dynamic Cheatsheet
updates one cumulative sheet after each ordered trajectory without an outcome
label. The sheet is supplied as one memory during planning and subtask
delivery, subject to the same delivery budget. These implementations adapt each
method's main memory-construction idea to AppWorld and the common worker;
they do not reproduce method-specific execution agents.

The ungoverned AppWorld run uses a 328-memory pool with retirement,
amendment, and consolidation disabled, evaluated under the same protocol.

On ScienceWorld, the four pools are built from saved Ouroboros trajectories
of the same 1,000 training variations, in the recorded order. External
writers consume only compacted action-observation traces. Training and test
item IDs do not overlap. Evaluation
uses the same fixed 1,000 test variations as the Ouroboros runs, the shared
\texttt{gemini-3.7-flash} Worker and environment adapter, no task replans, and
a frozen pool with at most 14 delivered memories. Native final-state scoring
is unchanged. The one-time cost of constructing each pool is reported
separately from test-time tokens.

On SkillFlow, PAST-Bench, and SkillsBench, the external methods update their
state online over the same task stream as Ouroboros with evolution, with the
same replan budget, native in-loop verifier, and a delivery budget of 14.
On SkillsBench, the 83 tasks run serially in canonical task-directory order,
and the official offline verifier scores each task before the external pool
is updated. ACE and AWM receive that score with the Worker trace;
ReasoningBank infers the outcome with its own judge; Dynamic Cheatsheet
receives only the Worker trace. Completion is the pass rate among tasks with
an official score, matching the Ouroboros runs.

\subsection{Compression and Retrieval Comparison}
\label{sec:compression-protocol}

\paragraph{Memory pools.}
\autoref{fig:retriever-thresholds} uses a fixed AppWorld snapshot of 104
memories containing 32,080 characters. We construct nested pools by
successively decreasing $\tau$ and consolidating pairs whose embedding cosine
similarity reaches the threshold. Embeddings use
\texttt{all-MiniLM-L6-v2} with 384 dimensions, and consolidated text is generated
by \texttt{gemini-3.7-flash}. Each eligible consolidation replaces its
inputs, and each newly consolidated memory is limited to 605 characters.
\autoref{tab:compression-pools} gives the sizes used in the plotted range.
All retrieval configurations use the same pool at a given $\tau$.

\begin{table}[!ht]
  \caption{Memory pools used in the compression--retrieval comparison.
  Lower thresholds continue consolidation from the preceding pool.}
  \label{tab:compression-pools}
  \centering
  \small
  \begin{tabular}{lrrrrrrr}
    \toprule
    $\tau$ & 0.40 & 0.45 & 0.50 & 0.55 & 0.60 & 0.65 & 0.70 \\
    \midrule
    Memories & 13 & 19 & 25 & 34 & 50 & 62 & 81 \\
    Content characters & 5,767 & 7,594 & 9,825 & 12,877 & 17,256 & 20,259 & 26,311 \\
    \bottomrule
  \end{tabular}
\end{table}

\paragraph{Shared evaluation controls.}
Each condition evaluates the same 168 AppWorld \texttt{test\_normal} tasks
using \texttt{gemini-3.7-flash}, experiment seed 20261002, 32 parallel
tasks, and at most two task replans. A fresh copy of the selected frozen
pool is loaded for every task. The Worker receives only the required
\texttt{run\_appworld\_code} interaction tool and memory guidance; skills,
evolved tools, and API documentation access are disabled. Official
final-state grading is performed after execution, without in-loop verifier
feedback. This controlled setting supplies the task-completion curves in
\autoref{fig:retriever-thresholds}.

\paragraph{Task-wide exposure budget.}
At most two distinct memory identifiers reach any model over the entire
task. Planning admits one memory; subtask delivery can fill the remaining
slot. Replanning reuses the planning memory, and on-demand retrieval stays
within the admitted identifiers. Repeated deliveries share the same slot.
Candidate budgets are two for each of strategic, procedural, and tool
memories and zero for base memories, with at most two memories per delivery.

\paragraph{Retrieval configurations.}
\emph{Full} enables semantic and keyword recall. Admission to the task-wide
budget ranks recalled candidates by cosine similarity to the query; for
planning, the query contains the task instruction without the environment's
grading boilerplate.
\emph{Keyword} disables semantic recall and replaces cosine-based admission
with task-seeded uniform sampling among keyword-recalled candidates.
\emph{Random} disables both semantic and keyword recall, uniformly samples
without replacement from the eligible memory pool, and uses task-seeded
uniform admission. All three configurations retain the Manager's
language-model curation after candidate recall and task-wide admission.
The plotted thresholds are 0.50--0.70 for Full, 0.45--0.65 for Keyword,
and 0.40--0.60 for Random, each at increments of 0.05.

\paragraph{Consolidation of the ungoverned pool.}
\label{sec:compression-large-pool}
\begin{figure}[!ht]
  \centering
  \includegraphics[width=.5\linewidth]{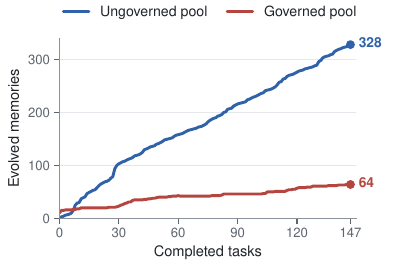}
  \caption{Evolved memories in the AppWorld pool with and without governance
  over the same 90 training and 57 development tasks.}
  \label{fig:appworld-growth}
\end{figure}

\autoref{fig:appworld-growth} shows the growth of the AppWorld pool with and
without governance.
\autoref{tab:compression-large-pool} applies the same consolidation
procedure to the 328-memory pool accumulated without governance, starting
each threshold from the unconsolidated pool. Evaluation uses the 168
\texttt{test\_normal} tasks, \texttt{gemini-3.7-flash}, seed 20261002, two
task replans, official final-state grading, the fixed base tools and
skills, and the default delivery budget of 14 memories without a task-wide
exposure cap. Full, Keyword, and Random follow the definitions above.
$p$-values are exact McNemar tests against the unconsolidated pool under
the same retrieval configuration.

\begin{table}[!ht]
  \caption{AppWorld Test task completion (\%) after consolidating the
  328-memory ungoverned pool. The last row gives the smallest $p$-value
  among the three retrieval configurations at each threshold.}
  \label{tab:compression-large-pool}
  \centering
  \small
  \begin{tabular}{lrrrrrr}
    \toprule
    Pool & Raw & $\tau=0.9$ & $\tau=0.8$ & $\tau=0.7$ & $\tau=0.6$ & $\tau=0.5$ \\
    \midrule
    Memories & 328 & 303 & 217 & 167 & 144 & 139 \\
    \midrule
    Full & 86.9 & 90.5 & 88.1 & 88.1 & 88.7 & 89.9 \\
    Keyword & 88.7 & 87.5 & 88.7 & 86.3 & 88.7 & 89.3 \\
    Random & 88.7 & 89.9 & 87.5 & 86.3 & 88.1 & 86.3 \\
    \midrule
    Min.\ $p$ vs.\ raw & -- & .263 & .824 & .388 & .648 & .359 \\
    \bottomrule
  \end{tabular}
\end{table}

\subsection{Snapshot Evaluation of the Evolution Boundary}
\label{sec:boundary-protocol}

Each benchmark uses one evolution stream that starts from the base assets
with no evolved memories or skills, runs with \texttt{gemini-3.7-flash} in all
three roles, and saves the full pool, memories with their embeddings together
with skills and tools, after a fixed number of training tasks. Each saved
pool is restored into a separate store and evaluated frozen; the pool is
compared before and after every evaluation and was unchanged in all runs.
The value of $f_1/T$ at a snapshot is the cumulative estimate over all memory
deliveries of the stream up to that point, computed in the same way as in
\autoref{fig:delivery-frequency-level}; \autoref{fig:evolution-boundary}
shows it after a centered running mean over three neighboring grid points.

\paragraph{ScienceWorld.}
The stream runs the first 1,000 training variations of the seed-20261004
order used for the main-table pool, with snapshots after 25, 50, 100, 200,
300, 500, and 1,000 variations. Each snapshot is evaluated once on the
1,000 test variations of \autoref{tab:protocol-overview}. The point without
evolved assets is the mean of three runs without evolution on the same
variations.

\paragraph{AppWorld.}
The stream runs the 90 training and 57 development tasks. The figure shows
the snapshots after 10, 25, 75, 100, 125, and 147 tasks, each evaluated
three times on \texttt{test\_normal} with two task replans; it reports the
mean task goal completion. The point without evolved assets is the mean of the three
runs without evolution in \autoref{tab:task-outcomes}.

\paragraph{PAST-Bench.}
The stream runs all 204 episodes once, with the 26 families processed
concurrently so that episodes from different families interleave; within a
family, episodes follow the prescribed branch order without restoring family
anchors. Snapshots are taken
after 25, 50, 100, and 204 completed episodes, and each is evaluated twice on
all 204 episodes with the native verifier scoring the final state. The point
without evolved assets is the mean of the three runs without evolution in
\autoref{tab:task-outcomes}.

\section{Trace-Derived Role Benchmark}
\label{sec:role-benchmark-construction}

End-to-end task scores do not show which agent role limits performance. This
benchmark therefore evaluates the Judge, Manager, and Worker separately on
frozen inputs derived from recorded runs.

\subsection{Cases and Labels}
\label{sec:role-cases}

We construct frozen role-level cases from recorded runs on the five
benchmarks in \autoref{sec:setup}. The benchmark contains
1,424 cases: 580 Judge, 260 Manager, and 584 Worker cases. A task may
contribute different role cases, but retries and repeated model runs do not
increase the case count. Each case stores a hash of its public input and is
paired with a separately stored scoring oracle.

The Judge cases comprise 370 task-level traces and
210 subtask-level traces from AppWorld (160) and PAST-Bench (50). Task-level
cases are balanced between native-verifier success and failure labels:
AppWorld has 120 cases, PAST-Bench 40, SkillFlow 78, SkillsBench 78, and
ScienceWorld 54. PAST-Bench's full native score is labeled success and scores below 0.5
are labeled failure; intermediate scores are omitted. On SkillFlow, SkillsBench,
and ScienceWorld, a partial score is labeled failure. The ScienceWorld cases pair
each of its 27 failed runs with a successful run of the same task type. A subtask-level
Judge case shows the full recorded subtask trace and the memories, skills,
and tools in play, and asks the Judge's asset-assessment prompt without
ground truth or verifier results. Each case adds one
unscored out-of-scope memory at a random position as a distractor. These
cases evaluate useful-asset attribution rather than task outcome.

Manager cases come from 260 other subtasks: AppWorld (200) and PAST-Bench
(60). The Manager sees only the subtask description
and the curation prompt. The candidates are the memories injected into that
subtask, plus three unscored out-of-scope distractors, in shuffled order; the memory budget is one, and an answer over budget scores
zero. Each case has one requirement:
select a memory that names an operation the subtask later called, and any
such memory counts when several exist. Worker cases replay read-only tools
against recorded observations and score one action rule and one expected
submission. Ground truth is assigned by native verifiers or deterministic
checks over the recorded traces; language models do not generate labels. A
memory is labeled useful when one of its instruction sentences names an
operation that the subtask called and that returned successfully. An
out-of-scope distractor concerns only an app or service the subtask neither
mentions, calls, nor has available, and is not scored. Eight SkillFlow Worker cases
whose public memory reproduced the target observation were excluded during
input screening.

\subsection{Scoring and Coverage}
\label{sec:role-scoring}

We report metrics separately: task-level Judge accuracy and failure recall;
useful-asset recall; Manager required-selection hit rate; and Worker action
adherence and correct delivery. The metrics are not combined into a single
score. Answer normalization uses only the frozen public input. A role
decision that cannot be recovered is excluded from that metric's denominator; missing responses and runner errors count as
failures. Worker metrics use all 584 cases.
Worker delivery normalization accepts equivalent source/result wrappers
when a successful public observation verifies both the source and complete
payload; an optional
\texttt{record\_id} selects among otherwise ambiguous public records.

All six model answer sets allow at most 16,384 output tokens and 16 turns.
Historical request timeouts range from 300 to 3,600 seconds; the
Qwen3.8-27B repair runs use 1,800 seconds. The four hosted models use
temperature zero. Qwen3.5-9B and Qwen3.8-27B are served locally with vLLM.
Following their model cards, Qwen3.5-9B and the Qwen3.8-27B repair runs use
temperature 1.0, top-$p$ 0.95, and top-$k$ 20, with presence penalties 1.5
and zero, respectively. The Qwen3.8-27B set retains earlier temperature-zero
responses; its empty-answer retries disable thinking and use temperature
0.7, top-$p$ 0.8, and presence penalty 1.5.

\subsection{Results}
\label{sec:role-results}

\begin{table}[!h]
  \caption{Role benchmark results (\%). $^\dagger$Unrecoverable decisions
  are excluded from the denominator: 1 of 370 task-level cases for Gemini 3.5
  Flash, 1 of 260 Manager cases for Seed 2.0 Lite, and 2 of 252 useful labels
  for Qwen3.5-9B.}
  \label{tab:role-benchmark}
  \centering
  \scriptsize
  \setlength{\tabcolsep}{3pt}
  \begin{tabular*}{\linewidth}{@{\extracolsep{\fill}}lcccccc@{}}
    \toprule
    & \multicolumn{3}{c}{Judge} & Manager & \multicolumn{2}{c}{Worker} \\
    \cmidrule(lr){2-4}\cmidrule(lr){5-5}\cmidrule(lr){6-7}
    Model & \shortstack{Task\\acc.} & \shortstack{Fail.\\rec.} & \shortstack{Useful\\recall} & \shortstack{Required\\hit} & \shortstack{Action\\adherence} & \shortstack{Correct\\delivery} \\
    \midrule
    Gemini 3.5 Flash & 59.3$^\dagger$ & 22.8$^\dagger$ & 63.5 & 46.5 & \textbf{100.0} & 93.0 \\
    Gemini 3.7 Flash & \textbf{59.7} & 24.3 & 65.1 & \textbf{48.8} & \textbf{100.0} & \textbf{99.3} \\
    Seed 2.0 Lite & 57.6 & 21.1 & \textbf{83.7} & 30.9$^\dagger$ & 99.3 & 98.8 \\
    GPT 6.1 Sol & 59.2 & \textbf{36.2} & 56.3 & 41.5 & 99.8 & 97.6 \\
    Qwen3.5-9B & 54.3 & 15.7 & 70.0$^\dagger$ & 8.8 & 78.1 & 73.8 \\
    Qwen3.8-27B & 58.6 & 26.5 & 45.2 & 48.1 & 99.8 & \textbf{99.3} \\
    \bottomrule
  \end{tabular*}
\end{table}

\autoref{tab:role-benchmark} reports each role metric with its own
denominator. Failure recall is the fraction of failed runs judged as failures; useful-asset
recall and the Manager and Worker metrics are pooled over the asset sources.
Failure recall remains low across models: 15.7--36.2\% on the
task-level cases, compared with 82.2--95.7\% success recall. With one memory
slot, the hosted models reach 30.9--48.8\% Manager required hit rate. Role
performance also varies within a model: among the four hosted models, Seed
2.0 Lite has the highest useful-asset recall (83.7\%) but the lowest Manager
required hit rate (30.9\%). On the subtask-level cases, the useful and neutral labels of
Gemini 3.7 Flash agree with those assigned by the Judge in the recorded runs
for 86.1\% of the target memories.

\section{Asset Reuse, Maintenance, and Cost}
\label{sec:reuse-cost-details}

\paragraph{Reuse breadth and maintenance.}
\autoref{tab:reuse-maintenance} includes both inherited and newly created
evolved assets; Used counts distinct evolved assets delivered by the Manager
or called by the Worker, and the operation columns count task-linked
operations. Task counts group retries under the same task identifier.
Amendments span all three asset
forms, while consolidation acts on memories.

\begin{table}[!ht]
  \caption{Reuse breadth and lifecycle operations. Multi-task counts assets
  used in at least two tasks; Max is the largest number of tasks using one
  asset. Retire excludes removals caused by consolidation.}
  \label{tab:reuse-maintenance}
  \centering
  \small
  \setlength{\tabcolsep}{4pt}
  \begin{tabular}{llrrrrrr}
    \toprule
    Dataset & Asset & Used & Multi-task & Max & Amend & Consol. & Retire \\
    \midrule
    AppWorld & Memory & 74 & 58 & 86 & 2 & 31 & 0 \\
             & Tool   & 19 & 14 & 90 & 8 & 0 & 1 \\
             & Skill  & 24 & 16 & 29 & 17 & 0 & 5 \\
    \midrule
    SkillsBench & Memory & 110 & 53 & 54 & 2 & 0 & 0 \\
                & Tool   & 21 & 4 & 3 & 0 & 0 & 0 \\
                & Skill  & 38 & 10 & 6 & 6 & 0 & 2 \\
    \bottomrule
  \end{tabular}
\end{table}

\paragraph{Pool composition.}
\autoref{tab:pool-composition} gives the content of the asset pool at the
end of one evolution run per benchmark. Every run starts from the same kind
of base pool: eight general tools (file read and write, Python execution,
package installation, web search and fetch, memory search, and image
viewing) plus one benchmark interaction tool, with no base skills or
memories. The SkillsBench task skills are supplied by each task and are not
part of the pool.

\begin{table}[!ht]
  \caption{Asset pool at the end of evolution. Tool memories describe the
  use of a specific interface. ScienceWorld is the frozen pool used in
  \autoref{tab:task-outcomes}, for which only totals are recorded.}
  \label{tab:pool-composition}
  \centering
  \small
  \setlength{\tabcolsep}{4pt}
  \begin{tabular}{@{}lrrrrrrl@{}}
    \toprule
    & \multicolumn{4}{c}{Evolved memories} & & & \\
    \cmidrule(lr){2-5}
    Benchmark & Strategic & Procedural & Tool & Total & \shortstack{Evolved\\skills} & \shortstack{Evolved\\tools} & Interaction tool \\
    \midrule
    AppWorld     & 9  & 10 & 20 & 39  & 30 & 1  & \texttt{run\_appworld\_code} \\
    SkillsBench  & 47 & 75 & 11 & 133 & 52 & 25 & \texttt{run\_task\_bash} \\
    SkillFlow    & 23 & 39 & 9  & 71  & 16 & 16 & \texttt{run\_task\_bash} \\
    PAST-Bench   & 35 & 16 & 1  & 52  & 3  & 0  & \texttt{past\_service\_call} \\
    ScienceWorld & -- & -- & -- & 124 & 19 & 0  & \texttt{scienceworld\_action} \\
    \bottomrule
  \end{tabular}
\end{table}

\subsection{External Baseline Performance and Cost}
\label{sec:external-baseline-results}

\autoref{tab:external-baseline-cost} reports test-time tokens separately
from external memory construction. AppWorld and ScienceWorld use frozen
pools, so their writer costs are one-time totals over source trajectories:
147 AppWorld tasks (90 training and 57 development) and 1,000 ScienceWorld
training tasks. AppWorld Test and Challenge reuse each method's same frozen
pool, so Challenge incurs no additional writer tokens. These construction
costs are not included in test-time tokens.

\paragraph{Paired comparisons.}
\autoref{tab:baseline-paired} pairs each baseline run with each of the three
runs of Ouroboros with evolution and sums the counts over the three
pairings, as in \autoref{tab:task-outcomes}. $p$-values are two-sided exact
McNemar tests on the summed discordant counts (paired Wilcoxon signed-rank
tests on the pooled score differences for PAST-Bench), unadjusted for
multiple comparisons.

\begin{table}[!ht]
  \caption{Paired comparisons with Ouroboros with evolution: baseline wins /
  Ouroboros wins / ties summed over the three runs, with $p$ in parentheses.
  AppWorld counts are at the task level.}
  \label{tab:baseline-paired}
  \centering
  \scriptsize
  \setlength{\tabcolsep}{2pt}
  \resizebox{\linewidth}{!}{%
  \begin{tabular}{@{}lcccc@{}}
    \toprule
    Benchmark & ACE & ReasoningBank & AWM & Dynamic Cheatsheet \\
    \midrule
    AppWorld Test & 19/20/465 (1.000) & 18/28/458 (.184) & 12/43/449 ($3.3\times10^{-5}$) & 35/12/457 (.001) \\
    AppWorld Challenge & 115/98/1038 (.273) & 94/110/1047 (.294) & 88/152/1011 ($4.3\times10^{-5}$) & 144/70/1037 ($4.7\times10^{-7}$) \\
    ScienceWorld & 89/268/2643 ($5.8\times10^{-22}$) & 74/241/2685 ($8.6\times10^{-22}$) & 86/244/2670 ($1.2\times10^{-18}$) & 73/453/2474 ($5.5\times10^{-68}$) \\
    SkillsBench & 7/25/216 (.002) & 10/16/217 (.327) & 6/24/215 (.001) & 9/21/213 (.043) \\
    SkillFlow & 9/50/433 ($5.3\times10^{-8}$) & 9/50/433 ($5.3\times10^{-8}$) & 11/46/435 ($3.3\times10^{-6}$) & 16/48/428 ($7.7\times10^{-5}$) \\
    PAST-Bench & 105/232/268 ($1.2\times10^{-15}$) & 118/220/267 ($3.2\times10^{-12}$) & 78/260/267 ($2.6\times10^{-25}$) & 164/172/269 (.138) \\
    \bottomrule
  \end{tabular}}
\end{table}

For SkillFlow, PAST-Bench, and SkillsBench, the external writers update their
state online. Mean evaluation tokens include the online Worker and writer
calls; writer totals are reported separately.

\begin{table}[!ht]
  \caption{External baseline outcomes and language-model costs. Mean test
  tokens include all recorded attempts; frozen-pool writer tokens are one-time
  totals excluded from test-time tokens.}
  \label{tab:external-baseline-cost}
  \centering
  \scriptsize
  \setlength{\tabcolsep}{4pt}
  \begin{tabular}{llrrr}
    \toprule
    Dataset & Method & Task score & Mean test tokens/task & Writer tokens \\
    \midrule
    AppWorld Test & ACE & 90.5/85.7\% & 196,538 & 883,804 total / 147 source tasks \\
                  & ReasoningBank & 88.7/75.0\% & 209,114 & 1,414,108 total / 147 source tasks \\
                  & AWM & 84.5/75.0\% & 182,566 & 1,101,037 total / 147 source tasks \\
                  & Dynamic Cheatsheet & 95.2/92.9\% & 173,623 & 1,816,388 total / 147 source tasks \\
    \midrule
    AppWorld Challenge & ACE & 83.5/68.3\% & 303,461 & 0 additional (Test pool reused) \\
                  & ReasoningBank & 80.8/63.3\% & 304,496 & 0 additional (Test pool reused) \\
                  & AWM & 77.0/56.8\% & 309,034 & 0 additional (Test pool reused) \\
                  & Dynamic Cheatsheet & 88.0/78.4\% & 314,189 & 0 additional (Test pool reused) \\
    \midrule
    ScienceWorld & ACE & 89.3\% & 116,497 & 7,122,895 total / 1,000 source tasks \\
                 & ReasoningBank & 89.7\% & 102,058 & 9,927,720 total / 1,000 source tasks \\
                 & AWM & 90.0\% & 120,214 & 7,131,391 total / 1,000 source tasks \\
                 & Dynamic Cheatsheet & 82.6\% & 164,289 & 11,957,940 total / 1,000 source tasks \\
    \midrule
    SkillFlow & ACE & 61.0\% & 1,065,191 & 2,762,456 total / 164 source tasks \\
              & ReasoningBank & 61.0\% & 993,814 & 3,880,443 total / 164 source tasks \\
              & AWM & 62.2\% & 1,264,779 & 2,073,076 total / 164 source tasks \\
              & Dynamic Cheatsheet & 62.8\% & 1,008,311 & 4,378,559 total / 164 source tasks \\
    \midrule
    PAST-Bench & ACE & 56.1\% & 193,748 & 1,363,290 total / 204 source tasks \\
              & ReasoningBank & 56.8\% & 188,833 & 1,945,751 total / 204 source tasks \\
              & AWM & 54.5\% & 147,174 & 67,279 total / 204 source tasks \\
              & Dynamic Cheatsheet & 61.5\% & 152,613 & 1,526,212 total / 204 source tasks \\
    \midrule
    SkillsBench & ACE & 69.9\% & 3,430,630 & 767,728 total / 83 source tasks \\
              & ReasoningBank & 75.3\% & 3,100,246 & 1,051,035 total / 83 source tasks \\
              & AWM & 69.5\% & 3,600,902 & 564,679 total / 83 source tasks \\
              & Dynamic Cheatsheet & 72.8\% & 3,873,700 & 1,134,625 total / 83 source tasks \\
    \bottomrule
  \end{tabular}
\end{table}

\paragraph{Computational cost.}
\autoref{tab:reuse-run-cost} reports mean per-task tokens on the same
recorded tasks without and with evolution, summing prompt, completion, and reasoning tokens
across all attempts and averaged over the three runs of each arm. On the
frozen benchmarks, AppWorld Test and ScienceWorld use 19.6\% and 11.3\% fewer
tokens after evolution; on the online streams, the run with evolution uses
more, mainly in the Worker. With evolution, the Worker accounts for most
tokens (58.9--80.9\%); the Manager accounts for 1.4--17.2\%.

\begin{table}[!ht]
  \caption{Per-task tokens without and with evolution, including retries.
  Worker includes planning, execution, and answer aggregation; Manager includes
  retrieval and asset updates, including memory distillation and tool
  generation.}
  \label{tab:reuse-run-cost}
  \centering
  \small
  \setlength{\tabcolsep}{5pt}
  \begin{tabular}{lrrrrr}
    \toprule
    & \multicolumn{2}{c}{Mean tokens (thousands)} & \multicolumn{3}{c}{Token share with evolution (\%)} \\
    \cmidrule(lr){2-3}\cmidrule(lr){4-6}
    Benchmark & w/o evo. & w/ evo. & Worker & Judge & Manager \\
    \midrule
    SkillsBench & 2,084 & 2,540 & 80.9 & 17.7 & 1.4 \\
    SkillFlow & 522 & 1,714 & 80.4 & 16.6 & 3.1 \\
    PAST-Bench & 103 & 145 & 58.9 & 23.8 & 17.2 \\
    ScienceWorld & 142 & 126 & 78.7 & 13.6 & 7.7 \\
    AppWorld Test & 186 & 149 & 70.9 & 22.9 & 6.2 \\
    AppWorld Challenge & 272 & 266 & 75.1 & 20.9 & 3.9 \\
    \bottomrule
  \end{tabular}
\end{table}

\end{document}